\documentclass{article} 
\usepackage{iclr2027_conference,times}
\iclrfinalcopy

\usepackage{amsmath,amsfonts,bm}

\def\eqref#1{equation~\ref{#1}}

\def\1{\bm{1}}

\DeclareMathAlphabet{\mathsfit}{\encodingdefault}{\sfdefault}{m}{sl}
\SetMathAlphabet{\mathsfit}{bold}{\encodingdefault}{\sfdefault}{bx}{n}

\usepackage{hyperref}
\hypersetup{pdftitle={Do Mixture-of-Experts Transformers Repair Routing Errors?}, pdfauthor={Ahmed Haj Ahmed, Lucas Bandarkar}}
\usepackage{url}
\usepackage{graphicx}
\usepackage{booktabs}
\usepackage{amssymb}
\usepackage{xcolor}

\newcommand{\ci}[2]{{\small$[#1,\,#2]$}}
\newcounter{findingctr}
\newcommand{\finding}[2]{\vspace{3pt}\refstepcounter{findingctr}%
  \noindent\textbf{Finding \thefindingctr.}\label{find:#1}~\textbf{\emph{#2}}}
\newcommand{\evid}{\\[1pt]\emph{Evidence.}~}
\newcommand{\interp}{\emph{Interpretation.}~}

\title{Do Mixture-of-Experts Transformers Repair Routing Errors?}

\author{Ahmed Haj Ahmed \\ Haverford College \And Lucas Bandarkar \\ University of California, Los Angeles}

\newcommand{\arxivacknowledgments}{%
\subsubsection*{Acknowledgments}
We thank Haverford College for providing the compute resources used in this work.
}

\begin{document}
\maketitle
\lhead{Preprint}

\begin{abstract}
Mixture-of-Experts (MoE) models can send tokens to the wrong expert: router quantization, expert pruning, model merging, and routing attacks cause this. Most of the resulting damage is gone by the final layer, which could be read as self-repair: the model undoing the error. But a deep network may shrink any disturbance of that size, whatever caused it. We test this by comparing each misroute with same-size random noise at the same point. Across over $1$M interventions on three MoE families, misroutes end with slightly \emph{more} damage than the noise. We find no evidence of repair, and dense models shrink similar-size noise more than MoE models. Two components shrink the damage: normalization and, where present, the shared expert, which cuts the damage to the output by 26--61\%, and more for misroutes than for noise. Routing adds damage: where later routers change their choices after an early misroute, freezing them removes 31--44\% of it. Late misroutes leave the most damage. The no-repair and router-freeze results hold under INT8 router quantization, which also harms tokens that keep their experts, by shifting gate weights. Methods that perturb routing should protect late layers most, calibrate early routers, and compare router changes with same-size noise rather than counting them.
\end{abstract}

\section{Introduction}
\label{sec:intro}

Sparse Mixture-of-Experts (MoE) transformers rely on a learned router to select, per token and per layer, a small subset of experts \citep{shazeer2017,switch}. Those choices can go wrong. Quantization changes which expert wins a close call, whether it rounds the router itself \citep{fang2026beyond} or reaches a full-precision router through errors from earlier layers \citep{fang2026beyond,sramoe}; pruning experts forces tokens onto the ones that remain, and skipping them drops computation \citep{lu2024experts}; merged models end up with routers mismatched to their experts \citep{mergerouting}; serving systems that pick a layer's experts one block early, to prefetch them, run experts the router might not have chosen \citep{pregated}; capacity limits drop tokens that overflow an expert \citep{switch}; and attackers steer routing on purpose, through crafted inputs \citep{misrouter} or bit flips in router weights \citep{lin2026groundhog}. Further out, anything that disturbs a router's arithmetic could flip a close choice, from batch-dependent numerics in inference servers \citep{he2025nondeterminism} to silent hardware faults \citep{dixit2021sdc}. All of these rely on, or test, the model's robustness to routing errors. Models are often robust to them, but we did not find work that establishes why, or where that robustness runs out.

Work on dense transformers suggests one answer: \emph{self-repair}, in which later layers partly undo damage to an earlier component, as if the network had detected the fault. It is documented across model families and scales, from whole attention layers \citep{mcgrath2023} to single heads \citep{rushing2024}, and traced to specific mechanisms: backup heads, copy suppression, and LayerNorm rescaling \citep{ioi,copysuppression,rushing2024}. It is also a known confound for interpretability, because a backup that takes over can hide an \emph{ablated} (removed) component's importance \citep{heimersheim2024,coax}. But all of this work removes a component. A routing error removes no module: it sends the token to the wrong expert. MoE models look as if they repair routing errors too: the change a routing error makes to a token's representation shrinks steadily with depth, and most of it is gone by the final layer. But there is a simpler explanation: a deep network may shrink any disturbance of a given size, whatever caused it. We call the first kind of robustness \emph{repair} and the second \emph{attenuation}. They fail in different places: repair would correct an error wherever it lands, while attenuation tolerates an error only if enough layers remain to shrink it. Which one MoE models rely on determines where the methods above are safe to use.

Our basic experiment is one forced routing error, of the same form as those the methods above cause. At one layer $\ell$ and token position $p$, we replace the router's first-choice expert with a random expert it did not choose. The new expert keeps the first choice's gate weight, the largest in the mix, and the token's other experts are unchanged. At every later layer we measure how far the token's representation has moved from where the unperturbed (\emph{clean}) run put it. We pair each misroute with its own \emph{matched null}: a random-direction perturbation at the same point, scaled to the size of the change this misroute caused. If self-repair exists in MoE models, then the misroute would end with less damage than its null; if the shrinking is only attenuation, the two would tie. More damage would mean the model responds to the error itself, but not by repairing it. The misroute and its null have the same size but different content. A routing error swaps in a real expert's output computed from this token, a structured vector of the kind later layers were trained on; the null spreads the same size evenly over thousands of directions, so nothing in it is specific to routing. A mechanism that responds to what the error is would treat the two differently; one that responds only to size would treat them the same.

Across $\sim$810K interventions (over $1$M including the quantization experiments) on three open MoE families (OLMoE, Qwen1.5-MoE, DeepSeek-V2-Lite) and two matched dense models, we report three results. \textbf{(R1)}~Misroutes end with slightly more damage than their matched nulls, the opposite of what repair predicts, and the dense models, given random perturbations of the same relative size, shrink them more in every depth band (Section~\ref{sec:norepair}). \textbf{(R2)}~We disable one downstream component at a time (the routers, normalization, attention, the MoE blocks, or the shared expert) by fixing it to its clean-run value at the perturbed position. The downstream routers turn out to add damage: fixing their choices and weights removes 31--44\% of it for early misroutes. Two components shrink it. Fixing each normalization layer's scale to its clean-run value, so it cannot respond to the error, leaves $1.3$--$3.1\times$ more damage in OLMoE's residual stream. The shared expert, an expert every token passes through regardless of routing \citep{deepseekmoe}, cuts the damage to the output by 26--61\% where present (Section~\ref{sec:decomp}). \textbf{(R3)}~The no-repair and router results hold for a real corruption, INT8 quantization of the router. Its expert changes do less damage than our random misroutes at the same token, and much of its damage falls on tokens that keep their experts but whose gate weights shift. We detect no repair of either kind (Section~\ref{sec:bridge}). Beyond these results, we contribute the matched-null test and the protocol behind it.

In short, we find no sign that MoE models repair routing errors. The shrinking is mostly not specific to routing errors, and when later routers change their choices in response to the error, more of the damage remains at the final layer. One exception is the shared expert, which cuts misroute damage more than noise damage, though only in the model's predictions, not in the residual stream, by a mechanism we leave open. For the methods that introduce routing errors, four consequences follow. (1)~Late layers are likely where pruning experts is riskiest: severe errors there keep the most damage. (2)~Router calibration may pay off most at early layers, where downstream routers spread the largest share of the damage. (3)~The rate at which routers change their choices, common evidence in quantization papers, mostly measures perturbation size: a random perturbation of the same size changes at least one later router's choice in 47--97\% of cases, nearly as often as the misroute. (4)~Because a misroute damages the misrouted token far more than any later token, rare but severe errors, such as attacks or hardware faults, may be largely hidden from corpus averages.

\section{Related work}
\label{sec:related}

When a component of a dense transformer is ablated, later layers partly compensate \citep{mcgrath2023,rushing2024}, through attention heads \citep{ioi,copysuppression} and LayerNorm rescaling \citep{rushing2024}. There, a module's output is deleted, and the question is what restores its function. Our setting differs: no module is removed. The token goes to the wrong expert, which adds an error to an otherwise intact representation. Of those two mechanisms, only one appears to carry over. We see no sign that attention shrinks the damage in our MoE or dense models, while normalization does, and on OLMoE freezing it removes 59--74\% of the shrinking (Section~\ref{sec:decomp}). By repair we mean a response to the routing error itself rather than to its size. The shared expert is an exception: it cuts misroute damage more than noise damage in the model's predictions, though not in the residual stream (Finding~\ref{find:shared}).

Two causal studies of MoE routing are closest to ours. \citet{yoon2026} ask whether trained routers choose good routes; we study how the network responds once a route is corrupted. \citet{engmann2026} find that simple statistics such as expert usage fail to predict the effect of removing an expert from these same three models. They attribute the tolerance of early-layer pruning to redundant early experts; we did not test pruning, but our results suggest another reason: an early error has many layers left to shrink it. Other work studies routing changes that compression produces \citep{fang2026beyond,sramoe,routercalib,fu2026eaquantenhancingposttrainingquantization,chen-etal-2025-eac,mergerouting} or that are chosen on purpose, by attacks \citep{misrouter,xu2026routehijackroutingawareattackmixtureofexperts,jiang2026sparsemodelssparsesafety,liang2026rasaroutingawaresafetyalignment} or by overrides that help \citep{dormantexperts,rewiring}. Our misroutes are drawn at random, making them a baseline for all of these. Appendix~\ref{app:related} gives more detail.

\section{Method}
\label{sec:method}

We compare every misroute with a null built for the same instance, matching its size and, where a claim requires it, its subspace or trajectory across layers. Guides to activation patching stress choosing the corruption and the metric with care \citep{zhang2024patching,heimersheim2024}; we add matching each control to its instance.

\textbf{Models and data.} Three open MoE families span several design axes: \textbf{OLMoE-1B-7B} (16 MoE layers, 64 experts, top-8, no shared expert), \textbf{Qwen1.5-MoE-A2.7B} (24 MoE layers, 60 routed experts plus four shared experts in one sigmoid-gated module, top-4), and \textbf{DeepSeek-V2-Lite} (26 MoE layers, 64 routed plus two ungated shared experts, top-6). The dense models are \textbf{OLMo-1B} (same depth, width, and lab as OLMoE) and \textbf{Qwen1.5-1.8B}, a dense model from the same family that shares Qwen1.5-MoE's normalization type (RMSNorm). All experiments use WikiText-2 \citep{wikitext} test sequences of $\ge$32 tokens truncated to 256; unless noted, each samples 1{,}000 positions (4 per sequence, $\ge$8 tokens from the start, $\ge$2 from the end) from $\ge$250 sequences. We report results by the depth at which the error is injected, in \emph{bands}: the early, mid, and late thirds of each model's MoE layers. The core experiments total $\sim$810K interventions (over $1$M with quantization).

\textbf{Interventions.} Table~\ref{tab:conditions} gives the protocol and the conditions. Condition (a) models a mild error: a router's own experts, wrongly weighted (the top two gate weights swapped). Condition (b) is a severe version of what pruning, early expert selection, merging, or an attack could produce: a real expert wrongly chosen, at the top expert's weight. Both keep the router's gate-weight values and change only which expert receives them. Section~\ref{sec:bridge} adds condition (f), which shifts the weights themselves, as quantization does on every token. These errors are not random noise in the residual stream, even when their cause is random. Quantization adds near-random rounding error to the router's weights, but the router passes it on only through its choice: on most tokens the experts stay and their gate weights shift slightly, and on close calls one expert is swapped wholesale for another. Either way, what reaches the residual stream is built from real expert outputs, which is what the random-direction nulls remove. The random-direction nulls (c) and (d) are scaled to the deviation that (a) and (b), respectively, caused, instance by instance, because how much of a perturbation survives depends strongly on its size. A null of any other size (a fixed nominal size, an average, or the size of a smaller misroute) compares sizes rather than causes, and such a mismatch can produce false routing effects. For the larger misroute (b), the nulls form a \emph{ladder}, each copying more of the misroute while leaving out what is specific to the token: (d) matches its size, and (e) is a real misroute direction borrowed from a \emph{different} token, rescaled to the same size. Writing $b$, $d$, $e$ for (b) and these nulls, the excess damage splits as $b{-}d = (b{-}e) + (e{-}d)$: the part due to this token's own direction, plus the part any misroute-like direction produces. Repair would make $b{-}d$ negative. Errors spanning several tokens or layers are in Appendix~\ref{app:taxonomy}.

\textbf{Causal ablations.} To see what each downstream component contributes, we disable one at a time during a misroute (b), by fixing it to its clean-run value, \emph{at the perturbed position only}. \emph{Router freezing} fixes the downstream routers' expert choices and gate weights, so the error cannot change later routing; we call such a change a \emph{cascade}. \emph{Module pinning} fixes the output of downstream attention, MoE blocks, or shared experts. \emph{Normalization freezing} fixes the downstream RMSNorm denominators: each norm still applies its clean scale but no longer responds to the perturbation. For OLMo-1B's LayerNorm we freeze both mean and variance, and also run a variance-only variant. Every ablation is verified by an identity check: applied to an unperturbed pass, it reproduces the clean run. Router freezing also passes a placebo: where no downstream router changes its choice, freezing has little effect. Components interact, so their separate effects need not sum \citep{multiplemediators}.

\textbf{Metrics and statistics.} At every later layer we record, at position $p$: how far the residual stream has moved from the clean run, in absolute terms and relative to the clean norm; the KL divergence between the perturbed and clean next-token predictions read from that layer with the logit lens \citep{logitlens} (\emph{lens KL}, our measure of \emph{functional damage}); and how routing changed, both as a yes/no \emph{flip} (did any chosen expert change?) and as \emph{gate mass moved} (total-variation distance between clean and perturbed gate weights). Throughout, \emph{shrinking} refers to relative deviation: in absolute size, nearly every perturbation in the MoE models grows with depth (median $1.3$--$12\times$ by the final layer), but more slowly than the clean residual stream, becoming a smaller fraction of it. We measure output damage at the perturbed token separately from damage at later tokens. We claim a direction of effect only where absolute deviation, relative deviation, and lens KL all agree (the \emph{three-metric rule}). Within one instance, relative deviation is absolute deviation divided by the same clean norm, so the two can disagree only when averaged over instances, which weights them differently; lens KL is the separate check. CIs use 2{,}000 bootstrap resamples of whole sequences.

\begin{table}[t]
\caption{\textbf{Protocol and conditions.} Top: how one instance is run. Bottom: the misroutes, their nulls, and the multi-site variants. Appendix~\ref{app:taxonomy} gives the full protocol; Appendix~\ref{app:walkthrough} follows one instance end to end.}
\label{tab:conditions}
\begin{center}\footnotesize
\begin{minipage}{\linewidth}
\textbf{One instance} $=$ (sequence, MoE layer $\ell$, token position $p$, seed), evaluated as a family of forward passes over that one sequence. \textbf{(1)~Clean pass}, run first, records every router's experts and gate weights, every RMSNorm denominator, and every block output. \textbf{(2)~Condition}: re-run with one change at $(\ell,p)$; its \emph{induced deviation} is $\Delta=\lVert h_\ell - h_\ell^{\mathrm{clean}}\rVert$ at $p$. \textbf{(3)~Null}: re-run with a random direction of norm exactly $\Delta$ at the same point --- matched per instance, so the pair differs in what caused the perturbation, not its size at injection. \textbf{(4)~Ablation}: re-run a condition with one downstream channel pinned to its clean-pass value. \textbf{(5)~Read out} at every later block, and report condition $-$ null as a paired difference with sequence-clustered bootstrap 95\% CIs.
\vspace{5pt}
\end{minipage}
\begin{tabular}{p{0.7cm}p{4.4cm}p{3.2cm}p{3.5cm}}
\toprule
Cond. & What changes & Null matched on & What the comparison isolates \\
\midrule
(a) & top-1/top-2 gate weights exchanged & --- & smallest synthetic misroute \\
(b) & top-1 expert replaced by out-of-set draw, weight kept & --- & a wrong expert taking the top gate weight ($\sim$3--5$\times$ the size of (a)) \\
(c) & random vector at block $\ell$ output & magnitude of (a) & generic decay at (a)'s size \\
(d) & random vector at block $\ell$ output & magnitude of (b) & generic decay at (b)'s size; $b{-}d$ $=$ total residual \\
(e) & another token's (b) direction, rescaled & magnitude of (b) $+$ expert-difference subspace & splits $b{-}d$ into token-specific $b{-}e$, subspace $e{-}d$ \\
(f) & gate weights shifted, same experts & magnitude of (f), random gate-weight shift & effect of gate weights (Section~\ref{sec:bridge}) \\
\midrule
span & wrong experts at $s$ contiguous positions & per-site magnitude & correlated corruption along the sequence \\
stack & same $p$ misrouted in first $m$ MoE layers & cumulative trajectory, clamped per layer & accumulating corruption across depth \\
\bottomrule
\end{tabular}
\end{center}
\end{table}

\section{Results}
\label{sec:results}

\begin{figure}[t]
\centering
\includegraphics[width=\linewidth]{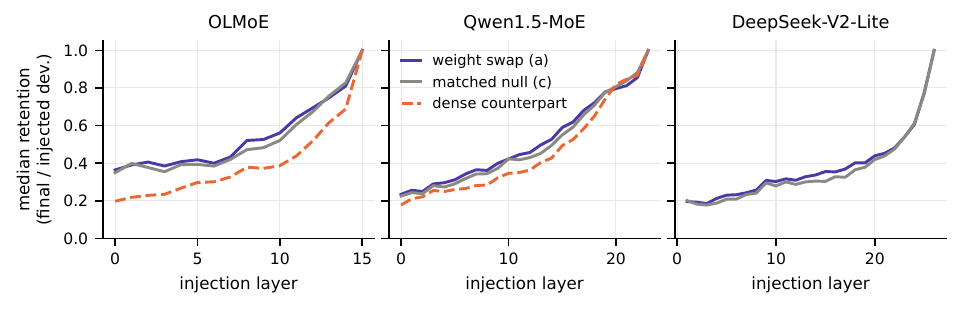}
\caption{How much of a perturbation survives to the final layer (median of final / injected deviation) vs.\ injection layer, for the weight swap (a) and its matched null (c). The two curves nearly coincide on all three models; the dense counterpart (dashed; OLMo-1B in the OLMoE panel, Qwen1.5-1.8B in the Qwen panel), given random noise of the same relative size, keeps less everywhere except Qwen's layers 20--22 and the final layer, where every curve is 1 by construction.}
\label{fig:decay}
\end{figure}

The weight swap (a), the smallest synthetic misroute, keeps 23--40\% of its initial deviation by the final layer when injected early, and 58--82\% when injected late (Figure~\ref{fig:decay}). Self-repair \citep{mcgrath2023,rushing2024} predicts this decay, but so does attenuation. The matched nulls test whether any of it is specific to routing.

\subsection{No routing-specific repair}
\label{sec:norepair}

\begin{table}[t]
\caption{\textbf{No routing-specific repair, for either misroute.} Paired difference in final-layer relative deviation between a misroute and its \emph{own} size-matched random null. Repair would make these \emph{negative}; every cell is positive. \emph{Left:} the swap of the top two experts' weights (a) against null (c), pooled over depth, with 95\% CIs and the share of pairs where it exceeds its null. \emph{Right:} the $\sim$3--5$\times$ larger misroute (b), which replaces the top expert, against its null (d), by band; all nine intervals exclude zero on both deviation metrics and eight of nine on lens KL (Table~\ref{tab:app-ladder}). The excess is real but small next to the median final deviation ($0.038$--$0.109$) and, in late bands, driven by the tails.}
\label{tab:norepair}
\begin{center}\footnotesize\setlength{\tabcolsep}{4pt}
\begin{tabular}{lcccccc}
\toprule
 & \multicolumn{3}{c}{(a) $-$ (c), pooled over depth} & \multicolumn{3}{c}{(b) $-$ (d), by injection band} \\
\cmidrule(lr){2-4}\cmidrule(lr){5-7}
Model & mean $\Delta$ rel.\ dev. & pairs $>$ null & $n$ & early & mid & late \\
\midrule
OLMoE-1B-7B      & $+0.0014$ {\scriptsize $[+0.0009,+0.0018]$} & 51\% & 16{,}000 & $+0.0081$ & $+0.0095$ & $+0.0047$ \\
Qwen1.5-MoE      & $+0.0016$ {\scriptsize $[+0.0010,+0.0022]$} & 51\% & 24{,}000 & $+0.0078$ & $+0.0082$ & $+0.0031$ \\
DeepSeek-V2-Lite & $+0.0026$ {\scriptsize $[+0.0020,+0.0033]$} & 54\% & 26{,}000 & $+0.0069$ & $+0.0078$ & $+0.0043$ \\
\bottomrule
\end{tabular}
\end{center}
\end{table}

\finding{norepair}{Misroutes end with slightly \emph{more} damage than their matched nulls, the opposite of what repair predicts, and dense models shrink similar-size random perturbations more.}
\evid The weight swap (a) leaves more damage than its matched null (c) on all three models, with intervals excluding zero (Table~\ref{tab:norepair}, left), and lens KL agrees on Qwen and DeepSeek (OLMoE's interval spans zero). Repair predicts the opposite sign, so the data show no overall repair. The excess is about $5\%$ of the damage still present at the final layer on OLMoE and Qwen, and about $18\%$ on DeepSeek, which shrinks perturbations more and so leaves less total damage. Only 51--54\% of instances are positive, so the mean is a small shift driven by the tails, not by a typical instance (Table~\ref{tab:app-r1bound}). OLMo-1B keeps less of a perturbation of the same relative size at all 15 layers before the last, and the RMSNorm-matched pair (Qwen1.5-1.8B vs.\ Qwen1.5-MoE) shows the same gap in every band, all intervals excluding zero (Appendix~\ref{app:norepair}).
\interp Most of the shrinking does not depend on what caused the perturbation, and MoE models are the \emph{weaker} shrinkers overall. The small excess is nonetheless real; Finding~\ref{find:residual} measures it for the larger misroute. \emph{In practice,} a wrong expert is tolerated only about as well as random noise of the same size.

\finding{residual}{The misroute's small excess over its null is token-specific in late layers.}
\evid The larger misroute (b) also leaves more damage than its own null (d) on all three metrics in nearly every band of every model (Table~\ref{tab:norepair}, right); the one exception, OLMoE's early-band lens KL, has an interval spanning zero (Appendix~\ref{app:norepair}). Null (e) splits this excess in two: the part any misroute-like direction produces, and the part that requires this token's own direction. The token-specific part accounts for 77--95\% of the late-layer excess in lens KL (up to $+0.024$); all three metrics agree on Qwen and DeepSeek, but on OLMoE only lens KL shows it.
\interp In late layers, most of the excess damage comes from the particular wrong direction this token received. Shrinking that responds only to size cannot remove it, and it arises where the fewest layers remain to shrink anything. Because null (e) borrows its direction from a \emph{different} token, the contrast isolates token-specificity rather than redundancy among experts (Appendix~\ref{app:extended}). \emph{In practice,} pruning is likely least safe in late layers, so pruning budgets should spare the last third of MoE layers first.

\subsection{Routers add damage; normalization and shared experts shrink it}
\label{sec:decomp}

After a misroute, later routers see a changed representation and may choose different experts (a cascade). We pre-specified two hypotheses: cascades spread the error (H-A), or they route around it and compensate (H-B). We test them causally, then ask what else shrinks the damage.

\begin{table}[t]
\caption{\textbf{The causal decomposition.} \emph{Top:} share of misroute damage that \emph{disappears} when downstream routers are frozen at their clean choices, so the cascade was adding it; computed over instances where at least one downstream router changed (including all instances moves each share by $\le$2 points). \emph{Bottom:} share \emph{absorbed} by the shared experts, measured by fixing their output to its clean value. Lens KL, with 95\% CIs; for the shared experts, residual-stream deviation agrees only in early layers and reverses later (Finding~\ref{find:shared}). Where no downstream router changed its choice, freezing has almost no effect ($\le{+}0.002$). OLMoE has no shared expert.}
\label{tab:decomp}
\begin{center}
\begin{tabular}{lccc}
\toprule
Model & early & mid & late \\
\midrule
\multicolumn{4}{@{}l}{\emph{Downstream routers: damage removed by freezing them}} \\
OLMoE-1B-7B      & 44\% \ci{32}{55} & 27\% \ci{20}{33} & 9\% \ci{5}{12} \\
Qwen1.5-MoE      & 31\% \ci{5}{48}  & 21\% \ci{17}{25} & 8\% \ci{6}{11} \\
DeepSeek-V2-Lite & 34\% \ci{24}{50} & 17\% \ci{13}{22} & 5\% \ci{3}{7} \\
\midrule
\multicolumn{4}{@{}l}{\emph{Shared experts: functional damage they absorb}} \\
Qwen1.5-MoE (4 shared, gated)  & 45\% \ci{33}{57} & 26\% \ci{13}{37} & 31\% \ci{23}{39} \\
DeepSeek-V2-Lite (2 shared)    & 61\% \ci{47}{75} & 45\% \ci{35}{57} & 40\% \ci{32}{50} \\
\bottomrule
\end{tabular}
\end{center}
\end{table}

\finding{cascade}{Cascades spread errors: freezing downstream routers removes 31--44\% of the damage from early misroutes, while how often routers switch experts mostly reflects perturbation size.}
\evid Among misroutes that triggered a cascade, freezing downstream routers at their clean choices removes 31--44\% of the damage from early misroutes and under a tenth from late ones (Table~\ref{tab:decomp}), and reduces damage in 66--85\% of instances. Where no downstream router changed its choice, so there was no cascade to block, freezing has almost no effect ($\le{+}0.002$). Residual-stream deviation gives the same shares to within 7 points on all three models, and reduces damage in more instances (83--98\%, against 66--85\% in lens KL). Fixing the whole output of downstream MoE blocks, not just their routing, removes $\sim$95\% of early-layer damage on OLMoE (lens KL $0.024 \to 0.001$), though replacing any module's output with its clean value moves the representation toward the clean run and so lowers damage by itself (Appendix~\ref{app:shared}). Counting routing changes, by contrast, barely tells a misroute from noise. Random noise of the same size changes at least one downstream router's choice in 47--97\% of instances, and the misroute raises that rate by at most $+0.01$ on all three models, and the borrowed direction (e) by at most $+0.04$. Measuring how much gate weight shifts (gate mass moved) does tell them apart: in early layers the misroute moves more gate weight than its null, by $0.037$/$0.051$/$0.086$ on OLMoE/Qwen/DeepSeek (all intervals excluding zero), with the gap shrinking with depth.
\interp For random misroutes, downstream routing changes on average spread the error (H-A) rather than compensate for it. Routing changes are only one part of what the downstream MoE blocks do, but they cause a measurable share of the damage, largest in early layers. In early and middle layers, almost any perturbation the size of a misroute pushes some expert across a router's top-$k$ cutoff, so a high flip rate shows only that the perturbation was large; gate mass moved is more informative. Appendix~\ref{app:cascades} reports a pilot on which experts cascades switch to. \emph{In practice,} router calibration \citep{routercalib} may pay off most at early layers, and a method's flip rate overstates its routing-specific harm; in single-token tests, report gate mass moved against a size-matched null.

\finding{norms}{On OLMoE, freezing the normalization layers' response raises misroute damage $1.3$--$3.1\times$ in the residual stream and $2.6$--$12\times$ in lens KL; on dense models given size-matched noise, the freeze's effect on lens KL is $12$--$21\times$ smaller.}
\evid We lead with relative deviation because its denominator, the clean run's norm, is unaffected by the freeze, so the freeze cannot change the metric itself. Freezing all downstream RMSNorm denominators at their clean values, so each norm keeps its clean scale but no longer responds to the perturbation, raises relative deviation in every band, in 95/95/84\% of instances from early to late. Lens KL rises further, so part of its larger ratio may come from how KL scales with deviation; a float32 rerun reproduces the deviation result, so it is not a bf16 precision artifact (Appendix~\ref{app:norms}). Pooled over injection layers 2 and 7, freezing only the first four downstream layers gives 11\% of the full effect on deviation and no detectable effect on lens KL, so many layers contribute (Figure~\ref{fig:mechanism}). Applied to OLMo-1B under size-matched noise, the same freeze is over an order of magnitude weaker at matched layers (Table~\ref{tab:app-precision}), and the Qwen pair, which shares the same norm type (RMSNorm), shows the same gap in every band, most clearly in lens KL. A variance-only LayerNorm freeze and a gradual blend of clean and live denominators confirm the result (Appendix~\ref{app:norms}).
\interp On OLMoE, most of the shrinking depends on the norms' live response, and it is a real change in the representation, not an artifact of the readout: it appears in the residual stream, even when only the first few norms are frozen, leaving the final norm live. This resembles the norm-rescaling part of dense self-repair \citep[measured there at the final LayerNorm;][]{rushing2024}. We see no sign here, in either architecture, of the attention-based compensation seen in dense ablation studies: fixing attention lowers damage slightly in both (Appendix~\ref{app:norms}). The two architectures depend on their norms to different degrees: the dense model's shrinking depends much less on its norms' live response (freezing them raises its damage only $1.1$--$1.4\times$ pooled, and at most $1.8\times$ at any layer), while the MoE models rely on it, a comparison still confounded with parameter count and perturbation type (Section~\ref{sec:discussion}). \emph{In practice,} methods that replace a norm's live rescaling with a fixed scale, which our freeze approximates, may make an MoE less robust to routing errors.

\finding{shared}{Shared experts absorb 45--61\% of early-layer functional damage and, in lens KL, absorb misroutes more than size-matched noise.}
\evid In early layers, fixing the shared experts' output to its clean value makes damage worse in both lens KL and deviation, for both models and in most instances (Table~\ref{tab:channels}, Appendix~\ref{app:shared}): the live shared experts were absorbing it, 45--61\% of early-layer lens KL (Table~\ref{tab:decomp}). DeepSeek's ungated shared experts absorb more than Qwen's gated ones in every band (intervals overlap), although Qwen's are twice as wide in total ($4{\times}1408$ vs.\ $2{\times}1408$ hidden units), so more width did not bring more absorption in this pair. In later layers, fixing the shared experts still raises lens KL but lowers deviation. The drop in deviation is expected, since fixing any module pulls the residual stream toward the clean run; but every other module we fix also lowers lens KL, while the shared experts raise it (Appendix~\ref{app:shared}). When we repeat the experiment with random-direction noise of matched size on the same instances, fixing the shared experts raises lens KL more for misroutes than for noise, by $0.008$ (Qwen) and $0.013$ (DeepSeek), but not in deviation, where the difference is indistinguishable from zero on Qwen and slightly negative on DeepSeek (Appendix~\ref{app:shared}).
\interp In early layers the shared experts absorb damage: apart from the norms (Finding~\ref{find:norms}), they are the only component whose fixing makes damage worse on every metric. In later layers the result is ambiguous: the shared experts may steer the perturbation into directions that matter less for the output, or the lens-KL rise may be an artifact of fixing them. We therefore claim absorption in early layers and only a reduction in lens KL beyond them, as the three-metric rule requires; fixing them to their clean value plus noise sized like their live response would separate the two readings. \emph{In practice,} compression may need to treat the shared expert as protection from routing errors, not just as capacity.

\subsection{Per token, damage is highest on the misrouted token}
\label{sec:pertoken}

\finding{pertoken}{A misroute damages its own token's prediction $8$--$288\times$ more than each prediction after it, so sequence averages hide it.}
\evid A single misroute adds $0.016$--$0.085$ KL to the misrouted token's own next-token prediction, more for later injections, but only $0.0003$--$0.0022$ to each token after it. Errors spread over many tokens still leave most predictions intact: after up to 32 consecutive misrouted tokens, the next 8 tokens keep the clean run's top prediction over 91\% of the time, whether the wrong experts are drawn independently or are the same at every position. Misrouting one token at \emph{every} layer compounds to a KL above $1$ at that token, yet its top prediction changes less than half the time, and the following tokens change far less (Table~\ref{tab:app-stack}, Appendix~\ref{app:pertoken}). Against a random null kept at the same size as the misroute at every layer (so the two differ only in direction), misrouting one token at many layers matches its null, except at the shallowest stacks ($m{=}1$--$2$ layers) and at full depth on OLMoE, where the misroute exceeds its null by $0.22$ KL; at full depth, Qwen shows no difference and DeepSeek the reverse (Appendix~\ref{app:pertoken}).
\interp A single router error damages the misrouted token most, and corpus averages hide that. Some attacks and hardware faults may produce errors like these: rare, severe, and at single tokens. For such errors, damage should be reported at the affected token as well as on average, and whether the top prediction changed should be checked directly, since a large KL does not imply it. Finding~\ref{find:norepair} concerns a single injected error; repeated errors can behave differently. A token-specific error direction stays small after one injection but can add up when injected at every layer, as on OLMoE.

\textbf{Measurement controls.} Without these controls, several numbers above would be misleading: sizing the null to a misroute $3$--$5\times$ smaller than the one tested makes routing appear to raise the rate of router changes by $+0.2$--$0.5$, rather than at most $+0.01$. Appendix~\ref{app:ledger} describes the other controls.

\section{The results hold under INT8 router quantization}
\label{sec:bridge}

So far, every error was synthetic: we chose which expert slot to corrupt and kept the gate-weight values fixed. This section tests our conclusions on a real source of routing errors from Section~\ref{sec:intro}: rounding the router weights to INT8 (per-tensor, round-to-nearest), with everything else unchanged (bf16). We report results for OLMoE here; Appendix~\ref{app:bridge} repeats the experiment on Qwen1.5-MoE and DeepSeek-V2-Lite and reports INT4, a stress test that changes experts on 76--97\% of tokens.

Before the main comparison, we run a pilot that quantizes one router at a time and records how its choices change. An INT8 router changes the chosen experts on 10--16\% of tokens, almost only where the router's choice was close. In 99\% of these cases it changes a single expert, and in 85\% the new expert is the one ranked next in the clean run. On the other 84--90\% of tokens it keeps the same experts but shifts their gate weights. INT8 errors are therefore frequent but mild, unlike condition (b), which replaces the top expert with a random one the router did not choose. These weight shifts are a second source of damage that our synthetic conditions held fixed.

To compare real and synthetic errors on equal terms, each \emph{arm} of the experiment (Table~\ref{tab:bridge-arms}, Appendix~\ref{app:bridge}) changes the routing of one token in an otherwise clean pass: either to what the quantized router chose, or to one of our synthetic conditions at that \emph{same} token. Each arm has a null matched to its size (and, for weight shifts, to their subspace). A final arm quantizes every router at once and compares it with a random null kept at the same size at every layer.

\finding{bridge}{INT8 router errors are gentler than our random misroutes, much of each router's damage falls on tokens whose experts it does not change, and we detect no repair of either expert changes or weight shifts.}
\evid Against its own matched null, a real expert change leaves no detectable excess on any metric, except at layer 2 in absolute deviation and gate mass moved; the upper bound of its 95\% interval is $3$--$9\%$ of the change's own mean final-layer relative deviation and $15$--$26\%$ of its mean lens KL, so Finding~\ref{find:norepair} extends to these real errors. A random misroute at the \emph{same} token leaves a larger excess at every depth on every metric, all intervals excluding zero. How harmful a change is depends far more on which slot it replaces than on which expert enters (Appendix~\ref{app:bridge}). With one router quantized, tokens whose experts do not change carry 39--57\% of total damage by summed deviation and 47--84\% by final-layer lens KL (but only 7--22\% by summed energy, which weights the few largest expert changes most). The real weight shift shows no detectable difference from a random shift of the same size and subspace at any layer tested: no sign of repair, or of extra harm from its direction. When every router is quantized, final-layer lens KL differs from a random null kept at the same size at every layer by an amount indistinguishable from zero, at most 6.2\% of the total damage. Freezing downstream routing removes 75\% of early-layer damage from expert changes and 33\% late. The same contrasts broadly replicate on Qwen1.5-MoE and DeepSeek-V2-Lite, with small exceptions noted in Table~\ref{tab:bridge-replication} (Appendix~\ref{app:bridge}); router freezing removes less early damage there (42--44\%).
\interp INT8 router errors are a mild kind of misroute (usually the next-ranked expert entering near the top-$k$ cutoff), so our random misroutes overstate their harm. The no-repair conclusion, so far limited to which expert is chosen, now also covers INT8's gate-weight shifts. Unlike in Finding~\ref{find:pertoken}, errors here do not add up across layers. A plausible reason is that errors add up only when they push in similar directions at each layer, and INT8's errors, mostly small weight shifts and single swaps to the next-ranked expert, do not.

\section{Discussion}
\label{sec:discussion}

All three results agree: we find no evidence that MoE models repair routing errors. Their robustness to routing errors is mostly generic: it depends mainly on an error's size and on how many layers remain to shrink it, and little on what the error is. One exception is the shared expert, which cuts misroute damage more than noise damage in the model's predictions (but not in the residual stream), for reasons we leave open.

\textbf{For quantization and compression.} Judge a router's robustness against a size-matched null, not by its flip rate. Flip rates, common evidence in quantization papers, mostly measure perturbation size (Finding~\ref{find:cascade}), and under INT8 much of each router's damage falls on tokens whose experts it does not change (Finding~\ref{find:bridge}). In single-token tests, gate mass moved separates misroutes from noise better than flip rate does, and, unlike flip rate, it also counts weight shifts. Under INT8, freezing downstream routers removes 75\% of early-layer damage from expert changes but only 33\% late, so router calibration and routing-consistency methods \citep{routercalib,fu2026eaquantenhancingposttrainingquantization,chen-etal-2025-eac} may help most in early layers. Quantization errors are frequent and mild, so corpus averages suit them; rare, severe errors also need per-token metrics (Finding~\ref{find:pertoken}).

\textbf{For pruning.} A model's tolerance to pruning early-layer experts likely does not carry over to late layers. That early-layer experts can often be removed has been attributed to redundant early experts \citep{engmann2026}. Our results suggest another reason: early perturbations of any kind we tested shrink, perhaps because they pass through the most layers of shrinking; a dense model shrinks similar-size noise even more, so this shrinking does not require experts. This tolerance may not hold where fewer layers remain (late layers, and perhaps shallow models, which we did not test) or where the error is specific to the token, which is where misroutes exceed their nulls (Finding~\ref{find:residual}). The same caveat may apply when an expert is judged unimportant because removing it barely hurts the model.

\textbf{For serving and reliability.} We did not test serving systems that choose experts a block early \citep{pregated} or numerical and hardware faults \citep{he2025nondeterminism,dixit2021sdc}. If their errors resemble ours, we expect them to shrink more the earlier they occur, to persist when they occur late, and to damage the affected token most (Appendix~\ref{app:extended}).

\textbf{For architecture.} Where routing corruption is expected, a shared expert may be worth including for robustness, consistent with recent evidence that shared experts reduce routing-induced variance at the cost of routing exploration \citep{li2026exploration}. In our two models, more width did not bring more absorption (Finding~\ref{find:shared}). Beyond early layers it may protect the output, but not the representation: the perturbation persists in the residual stream, so methods that read the representation directly, such as probes, should not assume the shared expert protects it. Appendix~\ref{app:extended} discusses what these results suggest about what fine-grained MoE training learns.

\textbf{Limitations.} The contrast between dense and MoE models rests on two pairs. Both pairs differ in total parameter count (the MoE models have $6$--$8\times$ more), so the contrast is as much between a small dense model and a large sparse one as between architectures. The dense models also receive size-matched noise rather than misroutes. Their other differences are not shared (OLMoE and OLMo-1B differ in norm type and training data, the Qwen pair in active parameter count), so a result that holds on both is stronger than either alone. We froze the normalization layers on OLMoE and Qwen1.5-MoE but not on DeepSeek-V2-Lite, so the normalization result is untested there. All three MoE models are fine-grained (60--64 experts, top-4 to top-8), so whether our findings hold for models with fewer, larger experts is open. All measurements use WikiText-2 with contexts of at most 256 tokens on base models, and we measure damage in the representation and the next-token prediction, not on downstream tasks. Finally, our conclusion that cascades spread damage covers randomly drawn misroutes at single tokens; deliberately chosen overrides can help \citep{dormantexperts,rewiring}. Appendix~\ref{app:extended} lists the controls we did not run.

\subsubsection*{Reproducibility statement}
The numbers in this paper derive from analysis scripts over raw records (over $1$M perturbed forward passes across three MoE models and two dense controls). All interventions are seeded; full regeneration of the depth-axis experiment reproduced recorded KL values bit-identically. Every ablation is verified by an identity check (applied to a clean pass, it reproduces the clean run), and router freezing has a placebo check: where no downstream router changes its choice, freezing has almost no effect. Statistics are sequence-clustered bootstrap CIs throughout; no pooled-token $p$-values are used.

\subsubsection*{AI use statement}
We used generative AI tools to implement experiment and analysis code, give feedback on the methodology and experimental design, refine hypotheses, and help interpret results. We did not use them to develop theoretical frameworks; synthetic data, mathematical claims and proofs, translation, dataset cleaning, and qualitative analysis do not apply to this work. We also used them to draft and edit text, create figures, and search the literature. We reviewed all AI-assisted work and take full responsibility for the content of this paper.

\arxivacknowledgments

\bibliography{refs}
\bibliographystyle{iclr2027_conference}

\appendix

\section{Extended related work}
\label{app:related}

\textbf{Sparse Mixture-of-Experts.} MoE layers send each token to a small subset of experts, chosen by a learned router \citep{shazeer2017,switch}. We study three open models, OLMoE \citep{olmoe}, Qwen1.5-MoE \citep{qwenmoe}, and DeepSeek-V2-Lite \citep{deepseekv2}, which differ in the number of experts, the number chosen per token (top-$k$), and whether they have shared experts. Recent work finds that shared experts make a layer's output vary far less when its routing is sampled rather than fixed \citep{li2026exploration}. That work trains its own models and measures the output of the layer whose routing was sampled; we follow an injected error through all later layers of pretrained models, compare it with matched noise, and find that the downstream shared experts absorb part of the damage.

\textbf{Self-repair in dense transformers.} When a component of a dense transformer is removed (ablated), later layers partly compensate \citep{mcgrath2023,rushing2024}, and the compensation has been attributed to LayerNorm rescaling and to attention. The attention part was first seen as \emph{backup heads} that take over when a primary head is removed \citep{ioi}. Copy-suppression heads are one known mechanism: they normally suppress an earlier head's output, so removing that head also removes their suppression, which looks like compensation \citep{copysuppression}. All of these results concern removing a module's output and asking what restores its function. Our perturbations instead remove no module: the token goes to the wrong expert, which adds an error to a representation that is otherwise intact. Under added errors, only normalization carries over: we see no sign that attention shrinks the damage in our MoE or dense models (Section~\ref{sec:decomp}), while on OLMoE, freezing normalization removes 59--74\% of the shrinking. One addition we found is the shared expert, which absorbs misroutes more than size-matched noise, though only in lens KL (Finding~\ref{find:shared}). Running the same ablations on both architectures (misroutes in MoE models, size-matched noise in dense ones) makes this comparison measurable.

\textbf{Causal analyses of MoE routing.} Two recent works are closest to ours. \citet{yoon2026} ask whether trained routers choose \emph{good} routes. Comparing the routes routers actually take with sampled alternatives of equal compute, they find that routers are well aligned on tokens the model is confident about but uninformative on fragile ones, and that updating only the final-layer router partly recovers reasoning performance. They study the quality of the router's \emph{choice}; we study how the network \emph{responds} when that choice is corrupted. Splitting our results into confident and fragile tokens in the same way is left to future work. \citet{engmann2026} test whether simple statistics (expert usage, activation norms, routing weights) predict the \emph{causal} effect of removing an expert, on the same three models we use, and find they do not; they attribute the tolerance of pruning early experts to redundancy among them. \citet{bandarkar2026knowledgelocalizationmixtureofexpertsllms} likewise deactivate experts, to locate factual knowledge, and suggest that redundancy among experts makes such ablations hard to interpret. Our results suggest another explanation, which we did not test on pruning: early errors may be tolerated because many layers remain to shrink them, and the shrinking is mostly generic rather than specific to routing errors (Section~\ref{sec:norepair}). Our measurement controls (Appendix~\ref{app:ledger}) extends their broader lesson, that simple statistics can mislead about causal effects in MoE models, to perturbation studies. Closest in method is recent work by \citet{caruzzo2026}. They split the change between two passes of the same MoE, with and without an in-context demonstration, into a routing term and a content term, and find the routing term's effect on outputs largely reproduced by matched-norm noise, while the content term is strongly direction-specific. That broadly agrees with our finding that misroutes behave much like size-matched noise. The designs differ: their routing changes come from context rather than injected errors, they patch every MoE block at once, and they neither follow a single error through depth nor report matching their nulls per instance.

\textbf{Routing under compression and corruption.} Work on compressing MoE models treats routing changes caused by compression as errors to detect or prevent \citep{fang2026beyond,routercalib,fu2026eaquantenhancingposttrainingquantization,chen-etal-2025-eac}, and routing errors have been reported to compound with depth after model merging \citep{mergerouting}. \citet{sramoe} qualify this: many routing changes under quantization barely alter the output, so they align only the tokens whose outputs do change. Our results qualify this view in two ways. The \emph{rate} of downstream routing changes mostly reflects perturbation size, since random noise of the same size changes routers nearly as often as a misroute (Section~\ref{sec:decomp}). The \emph{damage} those changes cause, however, is real: freezing downstream routers removes a share of it that is largest in early layers, which is where router calibration may help most.

\textbf{Routing as an attack surface.} Inputs can be crafted to steer routing away from safety-aligned experts and elicit harmful output \citep{misrouter,xu2026routehijackroutingawareattackmixtureofexperts}; causal analysis has identified the routers that matter for safety \citep{jiang2026sparsemodelssparsesafety}, and defenses that repair the experts under fixed routing have been proposed \citep{liang2026rasaroutingawaresafetyalignment}. These attacks \emph{optimize} the misroute toward a target output, while beneficial overrides deliberately re-select experts to \emph{help} \citep{dormantexperts,rewiring}, consistent with evidence that alternative good routes exist \citep{yoon2026} and that routers and experts are geometrically coupled \citep{geomcoupling}. Our misroutes are instead drawn at random, so they serve as a baseline for targeted ones. Applied to an attack, matched nulls would separate how much of a routing change's downstream effect comes from its size alone and how much from targeting; we did not find this control in the attack-and-defense literature. Our conclusion that cascades spread errors applies to random misroutes, not optimized ones. Reliability benchmarks for sparse models \citep{moerbench} and routing absorption in sparse attention \citep{aquino2026} are related, but neither measures what happens after a corruption under matched controls.

\section{The full intervention protocol}
\label{app:taxonomy}

\begin{figure}[h]
\centering
\includegraphics[width=0.94\linewidth]{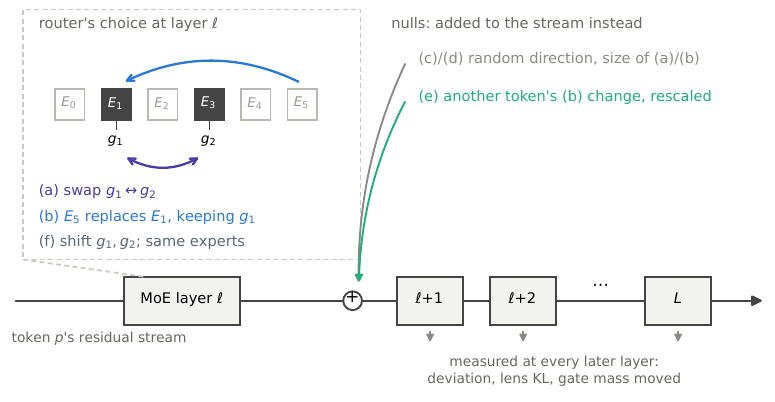}
\caption{The interventions. \textbf{Bottom:} token $p$'s residual stream passes through MoE layer $\ell$, where we intervene, and later layers $\ell{+}1 \ldots L$, where we measure. \textbf{Dashed panel:} the router's decision at $\ell$: experts $E_1$ and $E_3$ are chosen, with gate weights $g_1$ and $g_2$. Condition (a) swaps the two weights; (b) gives the top slot and its weight to an expert the router did not choose. \textbf{At $\oplus$:} the nulls instead add a vector directly to the residual stream: (c)/(d) a random direction scaled, per instance, to the deviation that (a)/(b) caused; (e) the change another token's misroute caused, rescaled. If the network repaired routing errors specifically, (a)/(b) would end with less damage downstream than these matched controls. Condition~(f) shifts $g_1$/$g_2$ without changing which experts are chosen, and is used in Section~\ref{sec:bridge}.}
\label{fig:ladder-schematic}
\end{figure}

This appendix gives the full protocol summarized in Section~\ref{sec:method} and Table~\ref{tab:conditions}; Figure~\ref{fig:ladder-schematic} draws it.

The interventions target one injection point $(\ell, p)$: MoE layer $\ell$, token position $p$. Conditions (a)--(e) keep the router's gate-weight values as they are: they change only which expert receives each weight, or add to the residual stream directly. This isolates the effect of expert \emph{choice} but leaves out one effect of real corruption: it also shifts the gate weights of the experts that stay chosen. Section~\ref{sec:bridge} adds these shifts as condition~(f); they carry much of INT8's damage. We rank experts by gate score, not slot order, since some routers output their top-$k$ unsorted.

\textbf{Instances and passes.} An \emph{instance} is one (sequence, injection point $(\ell,p)$, seed), evaluated with several forward passes over the same sequence. A \emph{clean pass} runs first and records everything the later passes need: the residual stream at $p$ at every layer, routing decisions, module outputs, and normalization statistics. Each condition then gets its own pass, identical to the clean one except for the single change that defines it. The misroutes (a)/(b) change the computation itself, since a different expert runs at $\ell$; the nulls (c)--(e) add a fixed vector to the residual stream at the output of block $\ell$, which is where a misroute at $\ell$ first enters the stream. We compare both kinds of change by their \emph{induced deviation}: the Euclidean distance between the condition's residual stream and the clean pass's, at block $\ell$'s output at $p$. Passes run in dependency order: a null's random direction comes from the instance seed, but its size is set only after the misroute pass it matches has recorded its induced deviation. Every misroute-versus-null comparison is a difference between two passes of the same instance, each measured against the same clean pass.

\textbf{(a) Weight swap.} Swap the top two experts' gate weights. With top-1 routing this changes which expert runs; with top-$k$ it moves weight within the chosen set. This is our smallest synthetic misroute.

\textbf{(b) Misroute.} Replace the top expert with one drawn uniformly from the experts the router did not choose, keeping its gate weight. This models a router that picks the wrong expert outright. Condition (b) causes deviations $\sim$3--5$\times$ larger than (a).

\textbf{(c)/(d) Size-matched random nulls.} A random-direction vector added to the residual stream at the same $(\ell, p)$, scaled \emph{per instance} to the deviation that (a) or (b), respectively, caused at the block output. These nulls measure how much a perturbation of that size shrinks, whatever its content. Matching (c) to (a) and (d) to (b) separately matters in practice: reusing the smaller (a)-sized null for condition (b) makes misroutes appear to raise the rate of router changes (Appendix~\ref{app:ledger}).

\textbf{(e) Borrowed-direction null.} The change that a misroute caused at the same layer for a \emph{different} token in the same sequence, rescaled to the current instance's size and added at $(\ell, p)$. This vector looks like a misroute (it lies in the space of differences between expert outputs) but is not this token's misroute. Writing $b$, $d$, $e$ for conditions (b), (d), and (e), the excess splits additively: $b{-}d$ (total: misroute over its random null) $=$ $b{-}e$ (token-specific: misroute over the borrowed direction) $+$ $e{-}d$ (subspace: borrowed direction over the random null). Each term is a paired difference in surviving deviation, so a positive $b{-}d$ is damage the misroute does \emph{beyond} a size-matched null: damage that shrinking by size alone cannot explain, and that repair would push below zero. (Using the token's \emph{own} misroute change would just reproduce the misroute.) Null (e) matters because a misroute's direction is structured, not random, and the direction alone can change how a network responds: in dense LLMs, the response to a norm-matched perturbation depends on how it aligns with feature directions, a dependence random and PCA directions do not show \citep{ferreira2026}. Because (e) is also a misroute direction, $b{-}e$ isolates what is specific to this token's own direction.

\textbf{Errors at several tokens or layers.} \emph{Span} misroutes force wrong experts at $s$ consecutive positions in one layer (the same wrong expert everywhere, or independent draws), against a null of size-matched noise at each position. \emph{Depth stacks} misroute the same position in each of the first $m$ MoE layers. Their null is \emph{trajectory-clamped} noise, built in three steps: (i) run the misroute stack and record its cumulative deviation from the clean run, $D_j$, at the output of each stacked layer $j$; (ii) in the null pass, add a random direction of size $D_1$ at the first stacked layer, where there is no deviation yet; (iii) at each later stacked layer's output, rescale the null run's current deviation from clean to size $D_j$, keeping whatever direction the null has evolved to and correcting only its size. After every stacked layer, the null's deviation matches the misroute stack's in size, and no new direction is added after the first layer, so the two differ only in direction. A null that instead adds a fresh vector at each layer, sized to the cumulative deviation, injects far too much in total and reverses the conclusions (Appendix~\ref{app:ledger}).

\textbf{What these interventions model.} The misroute conditions are simplified versions of failures that current methods can cause, and (b) is a severe one. Post-training quantization perturbs router scores, which can push a different expert across the top-$k$ cutoff \citep{fang2026beyond,sramoe}; compression leaves routers mismatched to their altered experts \citep{routercalib}; pruning an expert forces the tokens that chose it onto the remaining experts \citep{lu2024experts}; model merging breaks routing outright, with errors compounding over depth \citep{mergerouting}; serving systems that choose a block's experts from the previous block's state, so that they can be prefetched, run experts the block's own router might not have chosen \citep{pregated}; and crafted inputs steer expert choices on purpose \citep{misrouter}. Each of these can give a real expert the wrong weight or choose the wrong expert, the forms of (a) and (b). The one real error we measured, INT8 quantization, is milder than (b) (Section~\ref{sec:bridge}). Quantization also shifts the weights of the experts it leaves chosen, which is condition~(f).

Some sources fall outside these conditions, or are further from current practice. Skipping low-weight experts at inference \citep{lu2024experts} and dropping tokens that overflow an expert's capacity \citep{switch} remove an expert's contribution rather than replace it, which is closer to the ablation setting of dense self-repair studies; we do not model them. Numerical nondeterminism in batched serving \citep{he2025nondeterminism} and silent hardware faults \citep{dixit2021sdc} have not been measured on routers; since small perturbations to router scores change the chosen expert almost only on close calls (Appendix~\ref{app:bridge}), small numerical noise may cause INT8-like errors at isolated tokens, while a large fault such as a flipped exponent bit may not be limited to close calls. Span misroutes model a router that stays damaged over a stretch of text; depth stacks give the extreme case of a token misrouted at every layer. The nulls do not model any real error: each copies more of a misroute (its size, its subspace, its cumulative trajectory) while leaving out what is specific to the token. Any downstream difference between misroute and null can then be attributed to the misroute's content, including how later routers respond to it, rather than its size.

\textbf{Checking the ablations.} Every ablation is verified by an identity check: applied to a clean pass with the clean recorded values, it reproduces the clean run exactly (bit-exact for router freezing and pinning; within floating-point tolerance for recomputed normalization). Router freezing also has a placebo check: on instances where no downstream router changes its choice, freezing has almost no effect ($\le{+}0.002$). OLMo-1B's LayerNorm has no learned scale or bias; we freeze both its mean and its variance, and also run a variance-only variant that keeps re-centering live. That variant is the exact counterpart of the RMSNorm freeze, so the two norm types are frozen in the same way. Each ablation is applied alone, with all other components live. Components interact, so the effects need not sum, as causal mediation analysis of activation patching makes explicit \citep{multiplemediators}. We never use sequence-averaged output KL as a primary metric, since it spreads one token's damage over the whole sequence (Finding~\ref{find:pertoken}). We use the plain logit lens, not a tuned lens \citep{tunedlens}.

\section{One instance, end to end}
\label{app:walkthrough}
\newcommand{\wtSeq}{207}
\newcommand{\wtPos}{26}
\newcommand{\wtLayer}{0}
\newcommand{\wtSeqLen}{67}
\newcommand{\wtExpert}{51}
\newcommand{\wtDonor}{36}
\newcommand{\wtDelta}{0.0831}
\newcommand{\wtDeltaNoise}{0.0831}
\newcommand{\wtDeltaBorrowed}{0.0831}
\newcommand{\wtBD}{+0.0032}
\newcommand{\wtBE}{+0.0070}
\newcommand{\wtED}{-0.0038}
\newcommand{\wtMedBD}{+0.0032}
\newcommand{\wtRetB}{9\%}
\newcommand{\wtRetD}{8\%}
\newcommand{\wtRetE}{7\%}
\newcommand{\wtFlipsB}{4}
\newcommand{\wtFlipsD}{4}
\newcommand{\wtGmB}{0.180}
\newcommand{\wtGmD}{0.151}
\begin{table}[h]
\caption{The worked instance of Appendix~\ref{app:walkthrough}: OLMoE, sequence \wtSeq, position $p=\wtPos$ (sequence length \wtSeqLen), injected at the earliest sampled layer $\ell=\wtLayer$. To avoid cherry-picking, it was chosen by a fixed rule: of all 1002 earliest-layer instances with all three ladder conditions, this is the one whose final $b{-}d$ is closest to the median (\wtMedBD). Retention is final over injected relative deviation: absolute deviation grows with depth, but more slowly than the clean residual stream (Section~\ref{sec:method}).}
\label{tab:app-walkthrough}
\begin{center}\small\setlength{\tabcolsep}{4pt}
\begin{tabular}{lcccccc}
\toprule
condition & abs.\ dev.\ @ $\ell$ & final abs.\ dev. & retention & final lens KL & flips & gate mass \\
\midrule
(b) misroute ($\to$ $E_{51}$) & 0.0831 & 0.273 & 9\% & 0.0008 & 4 & 0.180 \\
(d) matched noise & 0.0831 & 0.240 & 8\% & 0.0008 & 4 & 0.151 \\
(e) borrowed (from $p=36$) & 0.0831 & 0.199 & 7\% & 0.0003 & 2 & 0.122 \\
\bottomrule
\end{tabular}
\end{center}
\end{table}

To make the protocol of Section~\ref{sec:method} concrete, Table~\ref{tab:app-walkthrough} follows one instance, chosen by a fixed rule so that it is not cherry-picked. Among the OLMoE instances at the earliest layer that have all three ladder conditions, (b), (d), and (e), we take the one whose final $b{-}d$ is closest to the median: the most typical instance on the paper's main comparison. The clean pass over sequence \wtSeq\ records the residual stream at $p=\wtPos$ and every downstream routing decision, module output, and normalization statistic. The misroute pass (b) gives the top slot at layer $\ell=\wtLayer$, with its gate weight, to expert \wtExpert\ (drawn from outside the chosen set), causing a deviation of $\Delta=\wtDelta$ at the block output. The null pass (d) adds a random vector, drawn from the seed and scaled to the recorded $\Delta$; the borrowed pass (e) rescales the misroute change recorded at position $p=\wtDonor$ to the same size. The per-instance matching is visible: all three conditions enter the network with the same deviation, to four decimal places.

Two of the paper's results are visible downstream in this instance, but the ladder is not. In relative terms, all three perturbations shrink to under 10\% of their initial deviation by the final layer (\wtRetB/\wtRetD/\wtRetE), with the misroute keeping slightly more than its nulls (Finding~\ref{find:norepair}). The random null changes \wtFlipsD\ downstream routers and the misroute \wtFlipsB, so counting routing changes cannot tell them apart (Finding~\ref{find:cascade}), while gate mass moved is larger for the misroute (\wtGmB\ vs.\ \wtGmD), as it is on average. This instance's own ladder contrasts ($b{-}d=\wtBD$, $b{-}e=\wtBE$, $e{-}d=\wtED$) are about the size of the instance-to-instance noise around the small averages of Table~\ref{tab:app-ladder}. A single instance shows how the protocol works, but every claim in this paper is an average over many instances.

\section{No routing-specific repair: the ladder on all three metrics}
\label{app:norepair}

\begin{figure}[t]
\centering
\includegraphics[width=\linewidth]{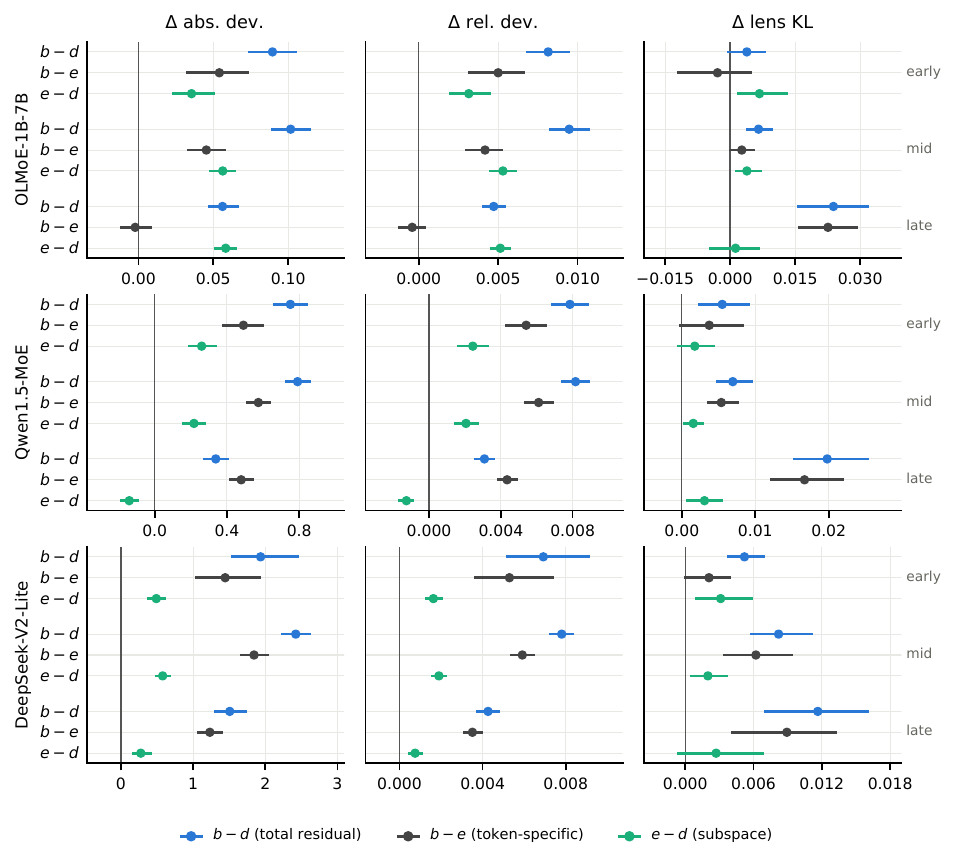}
\caption{Forest-plot view of Table~\ref{tab:app-ladder}: the ladder of nulls on all three metrics, by model (rows) and metric (columns), with the three contrasts in each band (point = mean, whisker = 95\% CI, bootstrapped over sequences). The three-metric rule holds where the $b{-}d$ (blue) contrast lies right of zero in nearly every band of every column. The late token-specific excess shows as the $b{-}e$ (dark) contrast far exceeding the subspace contrast $e{-}d$ (green) on $\Delta$ lens KL.}
\label{fig:app-ladder}
\end{figure}

Table~\ref{tab:app-ladder} reports the ladder contrasts of Finding~\ref{find:residual} on absolute deviation, relative deviation, and lens KL. The main contrast $b{-}d$ is positive, with intervals excluding zero, on all three metrics in nearly every band of every model, satisfying the three-metric rule of Section~\ref{sec:method}. The late excess in lens KL comes from the token-specific term $b{-}e$, on which all three metrics agree only for Qwen and DeepSeek. OLMoE's late-band $b{-}e$ is $+0.0226$ \ci{+0.0159}{+0.0296} on lens KL but null on both deviation metrics ($-0.002$ \ci{-0.012}{+0.008} absolute, $-0.0004$ \ci{-0.0013}{+0.0004} relative), so on OLMoE the token-specific excess appears only in lens KL. Figure~\ref{fig:app-ladder} shows the same contrasts as a forest plot. Two things are directly visible there: $b{-}d$ agrees across metrics, and on lens KL, in late layers, the token-specific term $b{-}e$ far exceeds the subspace term $e{-}d$.

\textbf{How much more the dense models shrink perturbations.} Finding~\ref{find:norepair} reports that both dense models keep less of a size-matched random perturbation than their MoE counterparts in every depth band; per layer, this holds everywhere except Qwen's layers 20--22 and the final layer, where retention is 1 by construction because no layers remain. For OLMoE vs.\ OLMo-1B, the gaps in retention by band are $+0.12$ \ci{+0.08}{+0.15}, $+0.07$ \ci{-0.00}{+0.12}, $+0.11$ \ci{+0.04}{+0.16} (early/mid/late). For the RMSNorm-matched pair, Qwen1.5-MoE-A2.7B vs.\ Qwen1.5-1.8B, they are $+0.045$ \ci{+0.025}{+0.069}, $+0.072$ \ci{+0.056}{+0.087}, $+0.062$ \ci{+0.046}{+0.079}, all three intervals excluding zero. The second pair matters because it removes the first pair's difference in normalization: OLMo-1B uses LayerNorm where OLMoE uses RMSNorm (and the two, though from the same lab, were trained on different data), whereas both Qwen models use RMSNorm. Qwen1.5-1.8B is not the model Qwen1.5-MoE came from: Qwen1.5-MoE was upcycled from the earlier Qwen-1.8B \citep{qwenmoe}, and how much training data the two Qwen1.5 models share is not documented.

\textbf{The excess as a share of the damage that remains.} Finding~\ref{find:norepair} reports the weight swap's excess both in absolute terms and as a fraction. The denominator is the median final-layer relative deviation under the weight swap ($0.0281$/$0.0327$/$0.0144$ on OLMoE/Qwen/DeepSeek): the damage still left at the output, which a repair mechanism would have had to remove. We deliberately divide by this surviving damage rather than by the deviation \emph{injected} at $\ell$. The injected deviation is larger by a factor of one over retention, so dividing by it would make every share look smaller without any change in the effect. The ratio is bootstrapped directly, resampling whole sequences and recomputing numerator and denominator together, so its interval includes the uncertainty in both.

Two qualifications apply. First, we chose the denominator after seeing the estimates, because it is easy to interpret; it is \emph{not} a threshold set in advance, and we do not claim to have passed one. The result is a bound on the size of the excess, in the same form as Section~\ref{sec:bridge}'s $3$--$9\%$ and $6.2\%$, and should be read as one. Second, the bound differs across models. DeepSeek's $17.8\%$ \ci{14.2}{22.4} is roughly three and a half times OLMoE's $4.8\%$ \ci{3.3}{6.3} and Qwen's $5.0\%$ \ci{3.0}{6.6}, because DeepSeek's excess is about twice as large and, since DeepSeek shrinks perturbations most, its remaining damage is about half as large. Two claims in Finding~\ref{find:norepair} therefore have different scope. That there is no overall repair holds on all three models, since it rests only on the sign of the excess and its one-sided bound. That the excess is small holds on OLMoE and Qwen; DeepSeek's larger share is reported separately rather than folded into a range.

\begin{table}[h]
\caption{\textbf{Finding~\ref{find:norepair} as two separate claims.} Condition (a) against its matched null (c), final-layer relative deviation, paired within instance, bootstrapped over whole sequences (2{,}000 resamples). \emph{Left of the divider, no overall repair:} repair predicts a \emph{negative} difference, and every bound is positive, so the data show no overall repair. \emph{Right, the excess is bounded:} its share of the damage still present at the final layer, with numerator and denominator resampled together. The median paired difference is one to two orders of magnitude below the mean, and its sign is close to a coin flip, so the significant mean is a small shift driven by the tails rather than by a typical instance.}
\label{tab:app-r1bound}
\begin{center}\footnotesize\setlength{\tabcolsep}{3pt}
\begin{tabular}{l ccc c ccc}
\toprule
& \multicolumn{3}{c}{\emph{no overall repair}} & & \multicolumn{3}{c}{\emph{excess bounded}} \\
\cmidrule(lr){2-4}\cmidrule(lr){6-8}
Model & mean $\Delta$ & 95\% CI & 1-sided 95\% & & median $\Delta$ & $\Delta>0$ & \shortstack{share of\\final damage} \\
\midrule
OLMoE-1B-7B      & $+0.00135$ & {\scriptsize $[+0.00092,+0.00180]$} & $+0.00098$ & & $+0.00001$ & 50.7\% & \phantom{0}4.8\% {\scriptsize $[3.3,\,6.3]$} \\
Qwen1.5-MoE      & $+0.00162$ & {\scriptsize $[+0.00098,+0.00216]$} & $+0.00108$ & & $+0.00005$ & 51.2\% & \phantom{0}5.0\% {\scriptsize $[3.0,\,6.6]$} \\
DeepSeek-V2-Lite & $+0.00256$ & {\scriptsize $[+0.00203,+0.00326]$} & $+0.00209$ & & $+0.00020$ & 54.4\% & 17.8\% {\scriptsize $[14.2,\,22.4]$} \\
\bottomrule
\end{tabular}
\end{center}
\end{table}

\begin{table}[h]
\caption{The ladder of nulls on all three metrics (final layer; paired per instance; 95\% CIs bootstrapped over sequences). $b$: misroute; $d$: size-matched random null; $e$: another token's misroute direction, same layer. The three-metric rule (Section~\ref{sec:method}) requires the columns to agree in sign.}
\label{tab:app-ladder}
\begin{center}\footnotesize
\begin{tabular}{llccc}
\toprule
band & contrast & $\Delta$ abs.\ dev. & $\Delta$ rel.\ dev. & $\Delta$ lens KL \\
\midrule
\multicolumn{5}{c}{\emph{OLMoE-1B-7B}} \\
early & $b-d$ & $+0.090$ {\scriptsize $[+0.074, +0.105]$} & $+0.0081$ {\scriptsize $[+0.0069, +0.0095]$} & $+0.0039$ {\scriptsize $[-0.0003, +0.0082]$} \\
early & $b-e$ & $+0.054$ {\scriptsize $[+0.033, +0.073]$} & $+0.0050$ {\scriptsize $[+0.0032, +0.0067]$} & $-0.0029$ {\scriptsize $[-0.0126, +0.0050]$} \\
early & $e-d$ & $+0.035$ {\scriptsize $[+0.024, +0.051]$} & $+0.0031$ {\scriptsize $[+0.0021, +0.0045]$} & $+0.0068$ {\scriptsize $[+0.0020, +0.0134]$} \\
mid & $b-d$ & $+0.102$ {\scriptsize $[+0.088, +0.114]$} & $+0.0095$ {\scriptsize $[+0.0083, +0.0107]$} & $+0.0066$ {\scriptsize $[+0.0039, +0.0096]$} \\
mid & $b-e$ & $+0.045$ {\scriptsize $[+0.033, +0.058]$} & $+0.0042$ {\scriptsize $[+0.0030, +0.0052]$} & $+0.0027$ {\scriptsize $[+0.0002, +0.0053]$} \\
mid & $e-d$ & $+0.056$ {\scriptsize $[+0.048, +0.065]$} & $+0.0053$ {\scriptsize $[+0.0045, +0.0061]$} & $+0.0039$ {\scriptsize $[+0.0015, +0.0071]$} \\
late & $b-d$ & $+0.056$ {\scriptsize $[+0.047, +0.065]$} & $+0.0047$ {\scriptsize $[+0.0041, +0.0054]$} & $+0.0238$ {\scriptsize $[+0.0163, +0.0316]$} \\
late & $b-e$ & $-0.002$ {\scriptsize $[-0.012, +0.008]$} & $-0.0004$ {\scriptsize $[-0.0013, +0.0004]$} & $+0.0226$ {\scriptsize $[+0.0159, +0.0296]$} \\
late & $e-d$ & $+0.058$ {\scriptsize $[+0.052, +0.065]$} & $+0.0051$ {\scriptsize $[+0.0046, +0.0057]$} & $+0.0013$ {\scriptsize $[-0.0046, +0.0065]$} \\
\midrule
\multicolumn{5}{c}{\emph{Qwen1.5-MoE}} \\
early & $b-d$ & $+0.751$ {\scriptsize $[+0.661, +0.842]$} & $+0.0078$ {\scriptsize $[+0.0068, +0.0089]$} & $+0.0055$ {\scriptsize $[+0.0025, +0.0091]$} \\
early & $b-e$ & $+0.491$ {\scriptsize $[+0.377, +0.597]$} & $+0.0054$ {\scriptsize $[+0.0043, +0.0065]$} & $+0.0037$ {\scriptsize $[-0.0002, +0.0084]$} \\
early & $e-d$ & $+0.260$ {\scriptsize $[+0.186, +0.336]$} & $+0.0024$ {\scriptsize $[+0.0016, +0.0033]$} & $+0.0018$ {\scriptsize $[-0.0005, +0.0044]$} \\
mid & $b-d$ & $+0.791$ {\scriptsize $[+0.725, +0.859]$} & $+0.0082$ {\scriptsize $[+0.0075, +0.0089]$} & $+0.0069$ {\scriptsize $[+0.0048, +0.0094]$} \\
mid & $b-e$ & $+0.574$ {\scriptsize $[+0.509, +0.638]$} & $+0.0061$ {\scriptsize $[+0.0054, +0.0069]$} & $+0.0054$ {\scriptsize $[+0.0035, +0.0075]$} \\
mid & $e-d$ & $+0.217$ {\scriptsize $[+0.161, +0.276]$} & $+0.0021$ {\scriptsize $[+0.0014, +0.0027]$} & $+0.0016$ {\scriptsize $[+0.0004, +0.0029]$} \\
late & $b-d$ & $+0.338$ {\scriptsize $[+0.279, +0.400]$} & $+0.0031$ {\scriptsize $[+0.0026, +0.0036]$} & $+0.0198$ {\scriptsize $[+0.0153, +0.0253]$} \\
late & $b-e$ & $+0.479$ {\scriptsize $[+0.419, +0.540]$} & $+0.0043$ {\scriptsize $[+0.0039, +0.0048]$} & $+0.0167$ {\scriptsize $[+0.0124, +0.0222]$} \\
late & $e-d$ & $-0.141$ {\scriptsize $[-0.187, -0.096]$} & $-0.0013$ {\scriptsize $[-0.0016, -0.0009]$} & $+0.0031$ {\scriptsize $[+0.0007, +0.0055]$} \\
\midrule
\multicolumn{5}{c}{\emph{DeepSeek-V2-Lite}} \\
early & $b-d$ & $+1.936$ {\scriptsize $[+1.543, +2.446]$} & $+0.0069$ {\scriptsize $[+0.0052, +0.0090]$} & $+0.0052$ {\scriptsize $[+0.0038, +0.0068]$} \\
early & $b-e$ & $+1.445$ {\scriptsize $[+1.045, +1.949]$} & $+0.0053$ {\scriptsize $[+0.0036, +0.0074]$} & $+0.0021$ {\scriptsize $[+0.0001, +0.0039]$} \\
early & $e-d$ & $+0.491$ {\scriptsize $[+0.391, +0.597]$} & $+0.0016$ {\scriptsize $[+0.0013, +0.0020]$} & $+0.0031$ {\scriptsize $[+0.0011, +0.0056]$} \\
mid & $b-d$ & $+2.423$ {\scriptsize $[+2.237, +2.622]$} & $+0.0078$ {\scriptsize $[+0.0073, +0.0083]$} & $+0.0082$ {\scriptsize $[+0.0057, +0.0113]$} \\
mid & $b-e$ & $+1.845$ {\scriptsize $[+1.663, +2.024]$} & $+0.0059$ {\scriptsize $[+0.0054, +0.0065]$} & $+0.0062$ {\scriptsize $[+0.0035, +0.0095]$} \\
mid & $e-d$ & $+0.578$ {\scriptsize $[+0.483, +0.682]$} & $+0.0019$ {\scriptsize $[+0.0016, +0.0022]$} & $+0.0020$ {\scriptsize $[+0.0005, +0.0037]$} \\
late & $b-d$ & $+1.508$ {\scriptsize $[+1.310, +1.740]$} & $+0.0043$ {\scriptsize $[+0.0037, +0.0048]$} & $+0.0116$ {\scriptsize $[+0.0071, +0.0157]$} \\
late & $b-e$ & $+1.232$ {\scriptsize $[+1.071, +1.397]$} & $+0.0035$ {\scriptsize $[+0.0031, +0.0039]$} & $+0.0089$ {\scriptsize $[+0.0040, +0.0131]$} \\
late & $e-d$ & $+0.276$ {\scriptsize $[+0.171, +0.401]$} & $+0.0008$ {\scriptsize $[+0.0005, +0.0010]$} & $+0.0027$ {\scriptsize $[-0.0006, +0.0068]$} \\
\bottomrule
\end{tabular}
\end{center}
\end{table}

\section{Cascades: stratified analysis and destinations}
\label{app:cascades}

\begin{figure}[t]
\centering
\includegraphics[width=\linewidth]{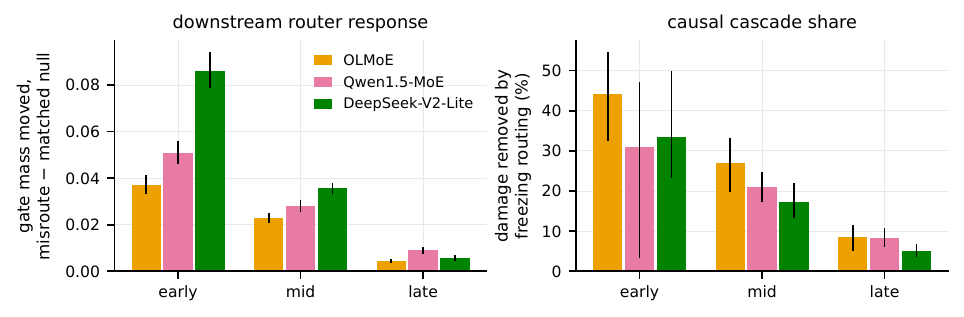}
\caption{Downstream routing changes and what they cost. Left: the misroute's excess over its matched null in downstream gate mass moved (Finding~\ref{find:cascade}). Right: share of misroute damage removed by freezing downstream routers at their clean choices, the causal test behind Table~\ref{tab:decomp}.}
\label{fig:cascade}
\end{figure}

Figure~\ref{fig:cascade} shows the two halves of Finding~\ref{find:cascade} side by side. On the left is the misroute's excess in downstream gate mass moved, which a yes/no flip rate cannot capture, because in early layers nearly every instance already changes some router. On the right is the share of damage removed by freezing downstream routers, which measures how much of the damage routing changes cause. Both shrink with injection depth, though the amount removed, as opposed to its share, does not fall steadily (on OLMoE, lens KL $0.011$/$0.006$/$0.007$ early/mid/late).

\textbf{The cascade result on both metrics, with intervals.} Finding~\ref{find:cascade} quotes the misroute's excess in downstream gate mass moved in early layers. In full it is $+0.037$ \ci{+0.033}{+0.041} on OLMoE, $+0.051$ \ci{+0.046}{+0.056} on Qwen and $+0.086$ \ci{+0.079}{+0.094} on DeepSeek, shrinking with depth (Figure~\ref{fig:cascade}, left). Fixing the whole output of downstream MoE blocks, rather than only their routing, takes early-layer lens KL on OLMoE from $0.024$ to $0.001$, an effect of $-0.023$ \ci{-0.030}{-0.017}. The router-freeze result also holds on relative deviation. Its deviation share, over the same instances as Table~\ref{tab:decomp}, is 37/23/9\% early/mid/late on OLMoE, within 7 points of the lens KL shares on all three models, and it reduces damage in more instances (83--98\%, against 66--85\% in lens KL). This test did not record absolute deviation, but the two deviations differ only by the clean run's norm, which the freeze does not change, so the 83--98\% also holds for it.

\textbf{The H-A/H-B question, by correlation.} Before the causal test of Finding~\ref{find:cascade}, we compared misroutes that triggered downstream routing changes with misroutes that did not (Table~\ref{tab:app-hab}). In 22 of the 23 non-empty cells (injection band $\times$ size tercile), misroutes that triggered routing changes have higher final damage, in six of them only slightly (ratio 1.01--1.25). Splitting by depth is essential. Pooled across depth, the same data falsely suggest that routing changes \emph{protect}: misroutes injected in the last layers have almost no downstream routers left to change, yet keep high final damage, so they fill the no-change group with high-damage cases (Appendix~\ref{app:ledger}). The dashed cells are largest-size terciles, where nearly every misroute changes some router, leaving no comparable no-change group.

\begin{table}[h]
\caption{The H-A/H-B question by stratification: mean final lens KL for misroutes that did vs.\ did not trigger downstream routing changes, within injection band $\times$ induced-size tercile (T0--T2). Late injection layers are excluded: almost no routers remain after them to change, so they would fill the no-change cell. Cells with fewer than 10 instances on either side are dashed.}
\label{tab:app-hab}
\begin{center}\small
\begin{tabular}{llccccc}
\toprule
Model & band & tercile & $n$ flip / no-flip & KL flip & KL no-flip & ratio \\
\midrule
OLMoE-1B-7B & L0--3 & T0 & 1273 / 61 & 0.0410 & 0.0017 & 23.87 \\
 & L0--3 & T1 & 1316 / 18 & 0.0124 & 0.0027 & 4.53 \\
 & L0--3 & T2 & 1327 / 7 & --- & --- & --- \\
 & L4--7 & T0 & 1166 / 168 & 0.0102 & 0.0040 & 2.54 \\
 & L4--7 & T1 & 1248 / 86 & 0.0132 & 0.0131 & 1.01 \\
 & L4--7 & T2 & 1311 / 23 & 0.0582 & 0.0207 & 2.81 \\
 & L8--11 & T0 & 977 / 357 & 0.0117 & 0.0093 & 1.25 \\
 & L8--11 & T1 & 1112 / 223 & 0.0253 & 0.0223 & 1.14 \\
 & L8--11 & T2 & 1239 / 95 & 0.0852 & 0.0434 & 1.96 \\
\midrule
Qwen1.5-MoE & L0--5 & T0 & 1717 / 283 & 0.0051 & 0.0016 & 3.28 \\
 & L0--5 & T1 & 1922 / 78 & 0.0091 & 0.0042 & 2.19 \\
 & L0--5 & T2 & 1982 / 18 & 0.0333 & 0.0052 & 6.36 \\
 & L6--11 & T0 & 1680 / 320 & 0.0057 & 0.0030 & 1.89 \\
 & L6--11 & T1 & 1848 / 152 & 0.0114 & 0.0097 & 1.18 \\
 & L6--11 & T2 & 1944 / 56 & 0.0310 & 0.0149 & 2.08 \\
 & L12--17 & T0 & 1561 / 439 & 0.0147 & 0.0089 & 1.65 \\
 & L12--17 & T1 & 1741 / 259 & 0.0206 & 0.0248 & 0.83 \\
 & L12--17 & T2 & 1864 / 136 & 0.0674 & 0.0540 & 1.25 \\
\midrule
DeepSeek-V2-Lite & L1--7 & T0 & 2245 / 89 & 0.0201 & 0.0015 & 13.33 \\
 & L1--7 & T1 & 2322 / 13 & 0.0142 & 0.0021 & 6.75 \\
 & L1--7 & T2 & 2331 / 3 & --- & --- & --- \\
 & L8--13 & T0 & 1878 / 122 & 0.0043 & 0.0023 & 1.85 \\
 & L8--13 & T1 & 1968 / 32 & 0.0079 & 0.0038 & 2.09 \\
 & L8--13 & T2 & 1996 / 4 & --- & --- & --- \\
 & L14--19 & T0 & 1754 / 246 & 0.0045 & 0.0034 & 1.31 \\
 & L14--19 & T1 & 1953 / 47 & 0.0125 & 0.0112 & 1.12 \\
 & L14--19 & T2 & 1996 / 4 & --- & --- & --- \\
\bottomrule
\end{tabular}
\end{center}
\end{table}

\textbf{Where cascades land (pilot).} A pilot on OLMoE (injection layers $\{2,7,12\}$, 250 positions) records which experts enter downstream chosen sets under the misroute (b) and its matched null (d). Under both, the median entering expert is the one the clean run ranked next (rank $k{+}1$); where both conditions change routing at the same layer, the entering sets are identical 44\% of the time; and no fallback set is specific to misroutes (the five most-entered experts take 23\% of misroute entries and 25\% under the null). Cascades therefore mostly land at the top-$k$ cutoff. The one misroute-specific signal is a small tail of deep reroutes: entries ranked deeper than $k{+}8$ make up 6.5\% of misroute entries against 0.9\% under the null ($+0.056$ \ci{+0.006}{+0.120}; only 151 entries), and they are not the injected expert reappearing (2 of 151).

\section{Normalization: precision, matched norm types, and partial freezes}
\label{app:norms}

Table~\ref{tab:app-precision} collects the checks on the normalization results of Finding~\ref{find:norms}. The float32 rerun reproduces the bf16 effects within overlapping intervals and with similar medians. The table shows lens KL without the validity cutoff (defined below); with it, the values are $+0.157$ \ci{+0.136}{+0.181} (bf16) and $+0.129$ \ci{+0.103}{+0.156} (float32). Freezing only the LayerNorm variance gives the same result as freezing both statistics, so the $\sim$20$\times$ gap between OLMoE and OLMo remains when both norms are frozen in the same way. A second, RMSNorm-matched pair (Qwen1.5-MoE-A2.7B vs.\ Qwen1.5-1.8B, a dense model from the same family; no LayerNorm on either side) independently reproduces the gap at every injection layer tested ($5$--$16\times$ at layers 3, 11 and 18; $12\times$ pooled, $+0.098$ \ci{+0.059}{+0.143} MoE vs.\ $+0.008$ \ci{+0.006}{+0.010} dense). The gap is therefore not an artifact of the OLMo pair's LayerNorm. On the Qwen pair, fixing attention lowers damage in both architectures ($-0.006$ \ci{-0.010}{-0.001} MoE, $-0.010$ \ci{-0.015}{-0.006} dense). On the OLMoE/OLMo pair it lowers damage by the same amount in both ($-0.0071$ \ci{-0.0103}{-0.0042} dense vs.\ $-0.0071$ \ci{-0.0096}{-0.0050} MoE).

\textbf{Could the effect be an artifact of the readout?} Freezing every downstream RMSNorm denominator includes the final norm before the output layer, which raises a separate concern. A perturbed residual stream with a larger norm, divided by the clean (smaller) denominator, gives rescaled logits, so lens KL can rise without any change in the underlying damage to the representation. A graded blend of the denominators cannot rule this out, because it produces a graded version of the same artifact. Relative deviation, $\lVert\text{pert}-\text{clean}\rVert/\lVert\text{clean}\rVert$, resolves it. Its denominator is the \emph{clean} run's norm, recorded once per instance and shared by every condition, so freezing the norms cannot change it. Under the full freeze, the same intervention Finding~\ref{find:norms} uses, relative deviation rises in every band. The frozen run's deviation is $3.1\times$/$2.3\times$/$1.3\times$ the free run's at early/mid/late depth (means $+0.176$ \ci{+0.164}{+0.188}, $+0.139$ \ci{+0.132}{+0.147}, $+0.057$ \ci{+0.054}{+0.060}), positive in 95/95/84\% of instances. The float32 rerun agrees: $+0.109$ \ci{+0.098}{+0.121} pooled, 91\% positive, with one non-finite record out of 900. This bounds the readout's contribution: the effect remains in the residual stream, at a smaller size. Absolute deviation is relative deviation times the instance's $\lVert\text{clean}\rVert$, so the two have the same sign in every instance and the 95/95/84\% figures hold for both; the \emph{mean} absolute deviation, however, cannot be recovered from these records. We therefore report the relative-deviation mean, apply the three-metric rule of Section~\ref{sec:method} to the sign, and use lens KL as the independent check.

The dose-response experiment, which freezes only the first $k$ downstream norms, is weaker evidence of a different kind. It leaves the final norm live, but also every norm after the first $k$, so it speaks to small $k$ rather than bounding the full-freeze number. At injection layer 12, however, $k{=}4$ reaches the final norm and equals the full freeze, so we report dose results over layers 2 and 7 only. There the full freeze's effect on relative deviation is about $9\times$ ($k{=}4$) to $100\times$ ($k{=}1$) larger. What it does show is that the freeze's effect is measurable without touching the readout. At injection layer~2, $k{=}1/2/4$ freezes layers 3, 3--4 and 3--6, and relative deviation still rises steadily ($+0.0015$; $+0.0040$ \ci{+0.002}{+0.006}; $+0.0109$ \ci{+0.008}{+0.014}). On lens KL the same layer-2 cells are negative and not significant, so for small $k$ the residual-stream metric is the \emph{more} sensitive of the two, the opposite of what a readout artifact would produce.

The metrics disagree on size: by band, freezing multiplies lens KL by $12.4\times$/$10.5\times$/$2.6\times$ (early/mid/late; band means $+0.25$/$+0.19$/$+0.12$) but relative deviation by only $3.1\times$/$2.3\times$/$1.3\times$. Part of the larger lens KL ratio may come from the readout or from KL growing faster than linearly with deviation, so Finding~\ref{find:norms} leads with deviation.

\textbf{Which records we drop, and how much it matters.} Without the normalization's stabilizing response, the residual stream occasionally blows up in bf16. We therefore use one validity rule for the filtered estimates: a record is dropped if any reported value is not finite, or if a value from an intervened run exceeds $10$ (for relative deviation, $10\times$ the clean norm). Checked on every arm of the main OLMoE ablation run, the rule matters only in the norm-freeze arm, with 23 non-finite and 21 over-threshold records on lens KL out of 15{,}030, and 24/8 on deviation, against zero in the free, attention and MoE-pinning arms, as expected, since only the norm freeze removes the stabilizing response. Tables~\ref{tab:app-precision} and~\ref{tab:app-graded} drop only non-finite records.

A cutoff chosen after seeing the data needs a sensitivity analysis, so Table~\ref{tab:app-cutoff} reports the norm-freeze estimate with no exclusion and at $5\times$, $10\times$ and $100\times$. First, the filter moves the estimate \emph{down} on both metrics: it weakens the claim rather than strengthening it, which is the conservative direction. Second, the two metrics respond differently. On relative deviation the estimate is flat from $5\times$ to $100\times$ ($+0.170$ to $+0.185$), so only the unfiltered mean is driven by blowups, whereas on lens KL it moves from $+0.192$ to $+0.293$ over the same range. Lens KL is heavy-tailed here, not just contaminated by blowups, which is another reason the finding leads with deviation. The float32 rerun, where blowups almost disappear (one non-finite deviation record and two lens KL records above the cutoff, out of 900), independently checks that the surviving effect is not a numerical artifact.

Finding~\ref{find:norms} quotes three ratios that do not all use this cutoff. The inflation factors ($1.3$--$3.1\times$ on deviation, $2.6$--$12\times$ on lens KL) are filtered. The dense/MoE split ($12$--$21\times$) is quoted unfiltered, since the dense arms produce no records near the threshold and filtering leaves them unchanged. Filtered, the split is $20.9\times$ on the OLMoE pair, essentially unchanged, and $8.7\times$ on the Qwen pair. Filtering moves only the Qwen figure, and lowers it, so the unfiltered range we quote is the more favorable one; filtered, it would be $8.7$--$21\times$.

\begin{table}[h]
\caption{Sensitivity of the norm-freeze estimate to the validity cutoff (OLMoE; paired mean with 95\% CI; ``dropped'' counts over-threshold records, deviation / lens KL, out of 15{,}030, beyond non-finite ones). The filter lowers the estimate on both metrics. On deviation the estimate is stable from $5\times$ up; on lens KL it is not, because the heavy tail is real rather than numerical. The lower block shows that the cutoff has no effect on the other ablation arms, which never approach the threshold.}
\label{tab:app-cutoff}
\begin{center}\small
\begin{tabular}{lcccc}
\toprule
cutoff & dropped & early, deviation & early, lens KL & pooled, lens KL \\
\midrule
none    & 0  & (blowup-dominated) & $+0.2927$ {\scriptsize $[+0.2528, +0.3363]$} & $+0.2034$ \\
$5\times$   & 13 / 108 & $+0.1698$ {\scriptsize $[+0.1604, +0.1800]$} & $+0.1923$ {\scriptsize $[+0.1729, +0.2130]$} & $+0.1489$ \\
$10\times$  & 8 / 21   & $+0.1755$ {\scriptsize $[+0.1638, +0.1879]$} & $+0.2533$ {\scriptsize $[+0.2216, +0.2869]$} & $+0.1863$ \\
$100\times$ & 6 / 0    & $+0.1851$ {\scriptsize $[+0.1687, +0.2050]$} & $+0.2927$ {\scriptsize $[+0.2526, +0.3374]$} & $+0.2034$ \\
\midrule
\multicolumn{5}{@{}l}{\emph{Other ablation arms, pooled lens KL, same cutoffs (none / $5\times$ / $10\times$ / $100\times$)}} \\
attention & 0 & \multicolumn{3}{l}{$-0.0040$ \ \ $-0.0049$ \ \ $-0.0040$ \ \ $-0.0040$} \\
MoE-block pinning & 0 & \multicolumn{3}{l}{$-0.0178$ \ \ $-0.0181$ \ \ $-0.0178$ \ \ $-0.0178$} \\
\bottomrule
\end{tabular}
\end{center}
\end{table}

\textbf{Why the norm-freeze value differs slightly across tables.} The full freeze at injection layers $\{2,7,12\}$ appears as $+0.145$ (dose-response run), $+0.161$ \ci{+0.139}{+0.185} (main run; Table~\ref{tab:app-precision}) and $+0.172$ \ci{+0.146}{+0.200} (graded sweep; Table~\ref{tab:app-graded}). These runs sample largely different positions, so they are independent estimates rather than failed repeats (replaying any one position is bit-identical), and the three land within $\pm 9\%$ of their midpoint. Early-band values also differ by definition: the main run's early band pools layers 0--4, while the other runs use layer~2 alone ($+0.25$ vs.\ $+0.3156$).

\textbf{Graded norm freeze: is the full freeze too extreme?} Finding~\ref{find:norms} freezes \emph{all} downstream RMSNorm denominators, which stops the norms from responding to any deviation, not only the misroute's. To test whether the inflation appears only under this extreme clamp, we blend frozen and live denominators, $(1{-}\alpha)\,\mathrm{clean}+\alpha\,\mathrm{live}$, and sweep the fraction of each denominator's response removed, $1{-}\alpha$ (Table~\ref{tab:app-graded}; 1000 positions, injection layers 2/7/12). The curve is smooth: the inflation is indistinguishable from zero until a quarter of the response is removed, is under $4\%$ of the full effect at half, $26\%$ at $0.8$ and $49\%$ at $0.9$, and then rises to the full-freeze value. The full-freeze number is therefore the end point of a gradual effect, not a jump caused by the clamp, and most of it appears only as freezing becomes nearly total. We did not test which layers' norms contribute most, or run the sweep on the dense model.

\begin{figure}[t]
\centering
\includegraphics[width=\linewidth]{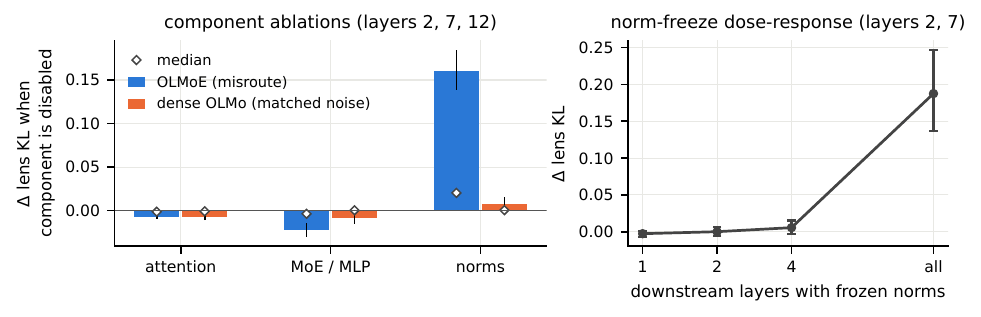}
\caption{Left: effect of disabling each component at matched injection layers, OLMoE under misroutes vs.\ dense OLMo under matched noise (bars = means with 95\% CIs; diamonds = medians). Disabling attention lowers damage slightly in both architectures, while disabling the norm response raises damage far more in the MoE. Right: the norm-freeze dose-response of Finding~\ref{find:norms}, lens KL against the number of downstream layers with frozen norms, pooled over injection layers $\{2,7\}$ (at layer 12, $k{=}4$ reaches the final norm and equals the full freeze). Freezing 1, 2 or 4 layers has no detectable effect on lens KL, while relative deviation rises at every $k$ (text); most of the effect appears only when nearly all downstream norms are frozen (Table~\ref{tab:app-graded}).}
\label{fig:mechanism}
\end{figure}

\begin{table}[h]
\caption{Precision and norm-type checks for the normalization results (injection layers $\{2,7,12\}$, pooled). The float32 rerun bounds bf16 numerical error; the variance-only LayerNorm freeze (re-centering left live) is the direct counterpart of the RMSNorm freeze and bounds the difference between the two norm types.}
\label{tab:app-precision}
\begin{center}\small
\begin{tabular}{lcc}
\toprule
Configuration & mean effect & median \\
\midrule
OLMoE, RMS freeze (bf16) & $+0.1608$ {\scriptsize $[+0.1375, +0.1847]$} & $+0.0203$ \\
OLMoE, RMS freeze (float32) & $+0.1475$ {\scriptsize $[+0.1119, +0.1902]$} & $+0.0188$ \\
dense OLMo, LN freeze (both stats) & $+0.0075$ {\scriptsize $[+0.0022, +0.0150]$} & $+0.0005$ \\
dense OLMo, LN freeze (variance only) & $+0.0074$ {\scriptsize $[+0.0024, +0.0149]$} & $+0.0005$ \\
\bottomrule
\end{tabular}
\end{center}
\end{table}

\begin{table}[h]
\caption{Graded norm freeze on OLMoE misroutes (is the full freeze too extreme?). The frozen RMSNorm denominator is a blend $(1{-}\alpha)\,\mathrm{clean}+\alpha\,\mathrm{live}$. Each entry is the increase in final-layer lens KL over the unfrozen misroute, as $1{-}\alpha$ (the fraction of each denominator's response removed) goes from 0 (no change) to 1 (the full freeze). Columns are the three injection layers, not depth bands: L2/L7/L12 are single layers, whereas a depth band elsewhere in the paper pools layers 0--4, 5--9 or 10--14. Pooled mean with 95\% CI; 1000 positions. The curve is smooth and steepens toward the full freeze, with no jump; values near zero at the low end are within measurement scatter.}
\label{tab:app-graded}
\begin{center}\small
\begin{tabular}{lcccc}
\toprule
$1-\alpha$ removed & L2 & L7 & L12 & pooled (95\% CI) \\
\midrule
$0.00$ (no-op) & $-0.0007$ & $+0.0000$ & $-0.0002$ & $-0.0003$ {\scriptsize $[-0.0005, -0.0001]$} \\
$0.10$ & $-0.0027$ & $-0.0002$ & $+0.0003$ & $-0.0009$ {\scriptsize $[-0.0022, +0.0000]$} \\
$0.25$ & $-0.0011$ & $-0.0004$ & $+0.0015$ & $+0.0000$ {\scriptsize $[-0.0014, +0.0013]$} \\
$0.50$ & $+0.0065$ & $+0.0015$ & $+0.0080$ & $+0.0054$ {\scriptsize $[+0.0025, +0.0084]$} \\
$0.70$ & $+0.0283$ & $+0.0136$ & $+0.0206$ & $+0.0208$ {\scriptsize $[+0.0151, +0.0276]$} \\
$0.80$ & $+0.0746$ & $+0.0312$ & $+0.0307$ & $+0.0455$ {\scriptsize $[+0.0335, +0.0605]$} \\
$0.90$ & $+0.1425$ & $+0.0673$ & $+0.0453$ & $+0.0850$ {\scriptsize $[+0.0691, +0.1039]$} \\
$0.95$ & $+0.2044$ & $+0.0953$ & $+0.0540$ & $+0.1179$ {\scriptsize $[+0.0997, +0.1385]$} \\
$0.98$ & $+0.2614$ & $+0.1183$ & $+0.0598$ & $+0.1464$ {\scriptsize $[+0.1236, +0.1713]$} \\
$1.00$ (full freeze) & $+0.3156$ & $+0.1361$ & $+0.0646$ & $+0.1719$ {\scriptsize $[+0.1458, +0.2001]$} \\
\bottomrule
\end{tabular}
\end{center}
\end{table}

\section{Shared experts: misroutes vs.\ noise, on both metrics}
\label{app:shared}

Table~\ref{tab:app-sharedcontrol} reports the pinning experiment of Finding~\ref{find:shared} repeated with random-direction noise, scaled per instance to the misroute each seed would produce (same instances). Shared experts absorb much of the noise too, so part of their absorption is not specific to misroutes, but they absorb misroutes more: on lens KL, the paired excess excludes zero on both models (Qwen's early-band excess alone spans zero). On DeepSeek the gap also changes with depth: nearly equal early (61\% vs.\ 60\%), clearly separated late (40\% vs.\ 18\%), in line with the token-specific excess of Finding~\ref{find:residual}. Qwen's late gap is also large (31\% vs.\ 17\%, with intervals overlapping slightly), but its early noise interval is too wide ($[13, 58]$) to tell whether the two are equal early, so the depth pattern is clear only on DeepSeek. There is one alternative explanation. Pinning itself adds a second perturbation, whose size follows how far the shared expert's \emph{input} has drifted. If misroutes disturb that input more than their noise counterparts do, part of the excess could come from this difference in pinning size rather than from a response to content. We cannot rule this out, since we did not record the shared expert's input deviation. On lens KL, the depth pattern fits a response to content better: the excess grows toward late layers (lens KL $+0.003$/$+0.003$/$+0.018$ on Qwen, $+0.007$/$+0.010$/$+0.022$ on DeepSeek), as the token-specific excess does.

\begin{table}[h]
\caption{\textbf{Every component on both metrics.} Effect of disabling each component during a misroute (intervened $-$ free, pooled over depth, 95\% CIs, \% of instances positive); positive means damage rose when it was disabled. Disabling attention or the MoE blocks lowers damage, which pinning any module does by default (see text); disabling normalization raises it. The two metrics agree for every component except the shared experts, and agree for those too in the early band (Finding~\ref{find:shared}).}
\label{tab:channels}
\begin{center}\footnotesize
\begin{tabular}{lcc}
\toprule
component disabled & $\Delta$ relative deviation & $\Delta$ lens KL \\
\midrule
attention (OLMoE) & $-0.011$ \ci{-0.012}{-0.010} \ 17\% & $-0.004$ \ci{-0.006}{-0.002} \ 29\% \\
MoE blocks (OLMoE) & $-0.073$ \ci{-0.077}{-0.070} \ 0\% & $-0.018$ \ci{-0.023}{-0.013} \ 16\% \\
normalization (OLMoE) & $+0.124$ \ci{+0.118}{+0.130} \ 91\% & $+0.186$ \ci{+0.168}{+0.205} \ 88\% \\
\midrule
shared experts (Qwen) & $-0.006$ \ci{-0.007}{-0.004} \ 36\% & $+0.015$ \ci{+0.012}{+0.019} \ 67\% \\
shared experts (DeepSeek) & $-0.001$ \ci{-0.002}{+0.001} \ 46\% & $+0.025$ \ci{+0.020}{+0.030} \ 84\% \\
\quad \emph{early band only} (Qwen) & $+0.014$ \ci{+0.011}{+0.017} \ 71\% & $+0.014$ \ci{+0.009}{+0.019} \ 73\% \\
\quad \emph{early band only} (DeepSeek) & $+0.010$ \ci{+0.005}{+0.013} \ 86\% & $+0.026$ \ci{+0.020}{+0.033} \ 89\% \\
\bottomrule
\end{tabular}
\end{center}
\end{table}
\textbf{The shared-expert result on both metrics.} Everything above uses lens KL. Repeating the same contrasts on relative deviation (measured in the residual stream and divided by the \emph{clean} run's norm, which is the same for every condition within an instance) splits the finding by depth. In the early band, deviation also shows absorption (paired $\mathrm{pinned}-\mathrm{free}$ of $+0.014$ \ci{+0.011}{+0.017} on Qwen and $+0.010$ \ci{+0.005}{+0.013} on DeepSeek, positive in 71\% and 86\% of instances); from the middle band on, it reverses (mid $-0.009$ and $-0.003$, both excluding zero; late $-0.024$ \ci{-0.025}{-0.022} and $-0.010$ \ci{-0.011}{-0.009}, positive in only 2\% and 5\%). The excess for misroutes over noise also differs by metric. Pooled and paired per instance, it is $+0.008$ \ci{+0.004}{+0.012} (Qwen) and $+0.013$ \ci{+0.010}{+0.016} (DeepSeek) on lens KL, against $+0.0006$ \ci{-0.0002}{+0.0013} and $-0.002$ \ci{-0.004}{-0.001} on deviation.

The other pinned modules help separate the effect of pinning itself from the effect of the component. Pinning any module replaces the output it actually produced with its clean-run output, so the intervention itself adds the difference between the two, and that difference grows with how far the module's input had drifted. A \emph{drop} in deviation under pinning is therefore what one expects by default. Table~\ref{tab:channels} shows every other pinned module producing it, as does the dense model's MLP ($-0.018$ pooled). The size of the effect cannot be compared across modules, since they pin different amounts of computation, but its sign can. Among the pinned modules, the shared experts are the only one whose lens KL \emph{rises}, and the only one whose deviation rises early. The late band shows this most clearly. There, pinning lowers deviation by similar amounts for the shared experts and for attention (DeepSeek $-0.010$ and Qwen $-0.024$, on either side of attention's $-0.014$ on OLMoE), yet lens KL rises for the shared experts and falls for attention. Pinning size alone does not explain this, though the comparison crosses models. Two explanations remain, and this design does not separate them. The shared expert may steer the perturbation into directions the output layer reads less, or the lens KL rise may itself be a readout side effect of the pinning. Under the three-metric rule of Section~\ref{sec:method}, we therefore make no directional claim about deviation outside the early band, and state Finding~\ref{find:shared}'s comparison with noise on lens KL only. The experiment that would decide, which we did not run, pins the shared experts to their clean value plus noise of the same size as their live response.

\textbf{Gated vs.\ ungated shared experts.} DeepSeek's ungated shared experts absorb more than Qwen's gated ones in every band, though the intervals overlap (Finding~\ref{find:shared}). With two models, we cannot tell whether the gate or training history is responsible for DeepSeek's larger absorption; both models fuse their shared experts into one MLP, so the number of shared experts amounts to that MLP's width.

\begin{table}[h]
\caption{Do shared experts absorb misroutes more than noise? The pinning experiment repeated with random-direction noise, scaled per instance to the misroute (same instances, via shared seeds). The paired row is the per-instance difference in absorbed damage, misroute minus noise. All values are lens KL: the same contrasts on residual-stream deviation are null on Qwen ($+0.0006$ $[-0.0002,+0.0013]$) and negative on DeepSeek ($-0.002$ $[-0.004,-0.001]$), so the misroute-specific part holds only in lens KL.}
\label{tab:app-sharedcontrol}
\begin{center}\small
\begin{tabular}{llccc}
\toprule
Model & band & misroute absorbed & noise absorbed & \\
\midrule
Qwen1.5-MoE & L0--7 & 45\% {\scriptsize $[33, 57]$} & 31\% {\scriptsize $[13, 58]$} & \\
 & L8--15 & 26\% {\scriptsize $[14, 36]$} & 21\% {\scriptsize $[12, 29]$} & \\
 & L16--22 & 31\% {\scriptsize $[22, 39]$} & 17\% {\scriptsize $[10, 25]$} & \\
 & \multicolumn{3}{l}{instance-matched excess (misroute $-$ noise): $+0.0077$ {\scriptsize $[+0.0045, +0.0119]$}} & \\
\midrule
DeepSeek-V2-Lite & L1--9 & 61\% {\scriptsize $[48, 75]$} & 60\% {\scriptsize $[45, 76]$} & \\
 & L10--17 & 45\% {\scriptsize $[35, 57]$} & 40\% {\scriptsize $[27, 54]$} & \\
 & L18--25 & 40\% {\scriptsize $[32, 50]$} & 18\% {\scriptsize $[12, 25]$} & \\
 & \multicolumn{3}{l}{instance-matched excess (misroute $-$ noise): $+0.0127$ {\scriptsize $[+0.0097, +0.0159]$}} & \\
\bottomrule
\end{tabular}
\end{center}
\end{table}

\section{Per-token and multi-site damage: full results}
\label{app:pertoken}

Averaged over the sequence, output KL stays small under misroutes, which looks like robustness. Finding~\ref{find:pertoken} shows that this is largely an effect of averaging; this appendix gives the numbers.

\textbf{The misrouted token vs.\ the tokens after it.} A single misroute adds $0.016$--$0.036$ KL to the misrouted token's own next-token prediction when injected early, and $0.042$--$0.085$ when injected late; the tokens after it see only $0.0003$--$0.0022$, $8$--$288\times$ less. Averaged over the whole sequence (at most 256 tokens here), the misrouted token's damage looks $16$--$113\times$ smaller than it is, and longer contexts should hide it more. This is the rare-but-severe setting. INT8 corruption (Section~\ref{sec:bridge}) is the opposite: frequent but mild, with much of its damage spread over the many tokens whose gate weights shift, so a corpus average describes it better. The right metric depends on the kind of corruption.

\begin{figure}[t]
\centering
\includegraphics[width=\linewidth]{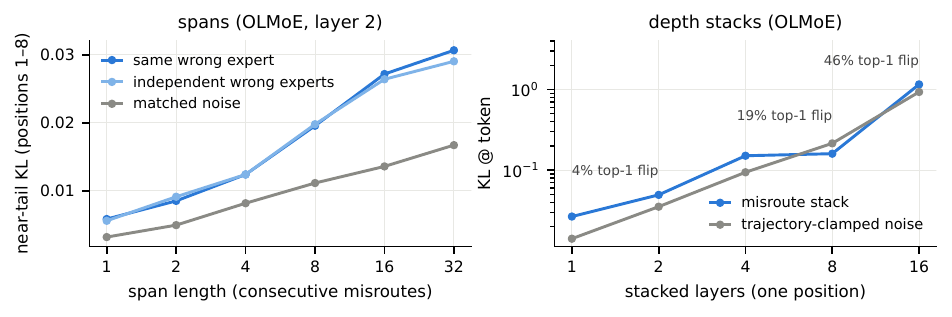}
\caption{Correlated misroutes on OLMoE. Left: damage at the tokens just after a span vs.\ span length, for three span conditions (same wrong expert, independent wrong experts, matched noise). Right: damage at the stacked token vs.\ number of stacked layers, for the misroute stack vs.\ trajectory-clamped noise, annotated with the measured rate at which the top prediction changes.}
\label{fig:multitoken}
\end{figure}

\begin{figure}[h]
\centering
\includegraphics[width=\linewidth]{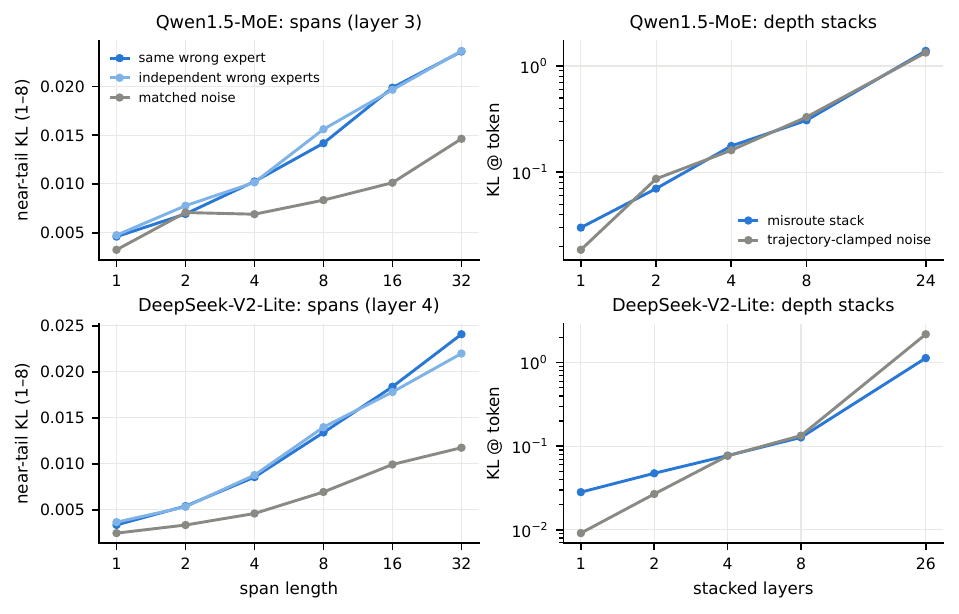}
\caption{Correlated misroutes on Qwen1.5-MoE (top) and DeepSeek-V2-Lite (bottom); axes as in Figure~\ref{fig:multitoken}. Damage after a span grows less than linearly with its length and shows no detectable dependence on whether the wrong experts are correlated; depth stacks mostly track their clamped nulls up to $m{=}8$, with small excesses at $m{\le}2$ (full-depth cells as in Table~\ref{tab:app-stacks}; not comparable across models).}
\label{fig:multitoken-app}
\end{figure}

\textbf{Spans.} After a span of $s{=}32$ consecutive misrouted tokens, the longest we tested, even the nearest following tokens (the \emph{near tail}: positions 1--8 after the span, with input tokens held fixed) reach at most $0.024$--$0.031$ KL and keep the clean top prediction at least 91.6\% of the time. Using the same wrong expert everywhere instead of independent draws changes near-tail KL by $\Delta = +0.0003$ \ci{-0.0001}{+0.0006} (OLMoE), $+0.0000$ \ci{-0.0002}{+0.0002} (Qwen) and $+0.0001$ \ci{-0.0001}{+0.0003} (DeepSeek), so it is no detectably worse. Misroute spans pass about $1.6\times$ as much damage to the following tokens as size-matched noise spans, pooled ($1.0$--$2.2\times$ by cell). Figure~\ref{fig:multitoken} (left) plots the span results on OLMoE, and Figure~\ref{fig:multitoken-app} the same on Qwen1.5-MoE and DeepSeek-V2-Lite.

\textbf{Depth stacks.} Misrouting one token at \emph{every} layer compounds to a KL of $1.1$--$1.4$ at that token, yet its top prediction changes in only 44--46\% of instances ($n{=}300$/model). The following tokens stay at $\le$0.039 KL and keep the clean top prediction 92--93\% of the time (Table~\ref{tab:app-stack}). Against trajectory-clamped noise, stacks are statistically indistinguishable at $m{=}4$ and $m{=}8$ on all three models. At $m{=}1$--$2$ a small positive excess remains in three of the twelve matched-depth cells (Qwen $m{=}1$, $+0.011$ \ci{+0.001}{+0.023}; DeepSeek $m{=}1$, $+0.019$ \ci{+0.003}{+0.046}, and $m{=}2$, $+0.021$ \ci{+0.003}{+0.049}). At full depth OLMoE exceeds its clamped null by $+0.22$ \ci{+0.07}{+0.38}, Qwen shows no difference ($+0.05$ \ci{-0.21}{+0.30}), and DeepSeek goes the other way ($-1.05$ \ci{-1.36}{-0.79}). Full-depth stacks cover different numbers of layers in each model (16/24/26), so they cannot be compared across models. All cells are in Table~\ref{tab:app-stacks}, and Figures~\ref{fig:multitoken} and~\ref{fig:multitoken-app} (right) plot each stack against its clamped null.

These results mark the limit of Finding~\ref{find:norepair}'s bound, which applies to a single injection: the direction-specific excess of Finding~\ref{find:residual} stays small after one injection but can add up when injected at every layer, as on OLMoE at full depth. One possible reason is that directions from differences between experts are ones the network reads, and random directions are not. Most shallow and medium stacks (9 of 12 cells) still match their clamped nulls; whether the excess adds up at full depth in general is what this design cannot settle, as the next paragraph explains.

The full-depth results differ in sign, but so does stack depth (16/24/26 layers), so we draw no cross-model conclusion; DeepSeek's negative difference fits its shared experts acting as a buffer (Finding~\ref{find:shared}) as well as its depth. Stacking the same $m$ layers in every model would separate the two: if the shared experts are responsible, the shared-expert models should show a smaller stack-minus-clamped difference than OLMoE in lens KL but not in deviation.

A null that instead adds fresh noise at every layer, sized to the misroute's cumulative deviation, injects far too much and makes misroutes falsely look milder than noise (Appendix~\ref{app:ledger}).

\begin{table}[t]
\caption{\textbf{Even the worst case we tested mostly harms one token.} One token misrouted at every MoE layer: damage at that token vs.\ the tokens after it ($n{=}300$/model; 95\% CIs on the rate at which the top prediction changes, ``top-1 flip''; near-tail: the 8 tokens after it).}
\label{tab:app-stack}
\begin{center}
\begin{tabular}{lcccc}
\toprule
Model & KL @ token & top-1 flip @ token & near-tail KL & near-tail top-1 \\
\midrule
OLMoE (16 layers)    & 1.16 & 46.3\% \ci{40.7}{52.0} & 0.038 & 92\% \\
Qwen (24 layers)     & 1.39 & 46.3\% \ci{40.3}{51.7} & 0.039 & 92\% \\
DeepSeek (26 layers) & 1.13 & 43.7\% \ci{38.0}{49.3} & 0.030 & 93\% \\
\bottomrule
\end{tabular}
\end{center}
\end{table}

\begin{table}[h]
\caption{Depth stacks in full: KL at the stacked token for the misroute stack vs.\ the trajectory-clamped noise null, their paired difference with 95\% CIs, and the measured rate at which the token's top prediction changes. Full-depth rows (bold $m$) are not comparable across models, which have different numbers of layers.}
\label{tab:app-stacks}
\begin{center}\small
\begin{tabular}{lrcccc}
\toprule
Model & $m$ & stack KL & clamped KL & stack $-$ clamped & flip rate \\
\midrule
OLMoE-1B-7B & 1 & 0.027 & 0.014 & $+0.012$ {\scriptsize $[-0.000, +0.034]$} & 4\% \\
 & 2 & 0.049 & 0.035 & $+0.014$ {\scriptsize $[-0.006, +0.039]$} & 7\% \\
 & 4 & 0.151 & 0.094 & $+0.057$ {\scriptsize $[-0.001, +0.125]$} & 14\% \\
 & 8 & 0.160 & 0.215 & $-0.055$ {\scriptsize $[-0.139, +0.016]$} & 19\% \\
 & \textbf{16} & 1.158 & 0.933 & $+0.224$ {\scriptsize $[+0.069, +0.377]$} & 46\% \\
\midrule
Qwen1.5-MoE & 1 & 0.030 & 0.019 & $+0.011$ {\scriptsize $[+0.001, +0.023]$} & 5\% \\
 & 2 & 0.070 & 0.087 & $-0.017$ {\scriptsize $[-0.087, +0.039]$} & 7\% \\
 & 4 & 0.177 & 0.161 & $+0.016$ {\scriptsize $[-0.079, +0.110]$} & 12\% \\
 & 8 & 0.308 & 0.331 & $-0.023$ {\scriptsize $[-0.128, +0.089]$} & 15\% \\
 & \textbf{24} & 1.387 & 1.336 & $+0.051$ {\scriptsize $[-0.209, +0.302]$} & 46\% \\
\midrule
DeepSeek-V2-Lite & 1 & 0.028 & 0.009 & $+0.019$ {\scriptsize $[+0.003, +0.046]$} & 5\% \\
 & 2 & 0.048 & 0.027 & $+0.021$ {\scriptsize $[+0.003, +0.049]$} & 6\% \\
 & 4 & 0.077 & 0.077 & $+0.000$ {\scriptsize $[-0.053, +0.043]$} & 11\% \\
 & 8 & 0.128 & 0.134 & $-0.007$ {\scriptsize $[-0.042, +0.028]$} & 15\% \\
 & \textbf{26} & 1.134 & 2.186 & $-1.052$ {\scriptsize $[-1.361, -0.789]$} & 44\% \\
\bottomrule
\end{tabular}
\end{center}
\end{table}

\section{Router quantization: full design and results}
\label{app:bridge}

This appendix gives the full design and results behind Section~\ref{sec:bridge}. The design avoids several problems with simply quantizing the router and comparing outputs. The single-token arms give the results on expert changes and weight shifts; the depth test gives the full-depth result.

\textbf{Measure before comparing.} We did not know how often the real corruption occurs or how large it is, so before any comparison the pilot of Section~\ref{sec:bridge} quantizes one router at a time and records how its choices change. Beyond the figures given there, changes happen almost only where the router's choice was close: the probability of a change is 37\% in the quartile of tokens with the smallest clean margin and 0.0\% in the quartile with the largest.

\textbf{Isolate one token.} The real corruption changes every token's routing at once, so an effect read directly off the quantized model mixes one token's corrupted routing with its neighbors', which reach it through attention. The single-token arms avoid this. From one quantized forward pass we identify the tokens whose experts changed and record the router's output $Q$ there, then re-run with a single token's routing fixed to $Q$ in an otherwise clean pass.

\begin{table}[t]
\caption{\textbf{The quantization arms.} Each arm fixes one token's router output at $(\ell,p)$ in an otherwise clean forward pass. $Q$ is the quantized router's output at that token, and $D_\bullet$ a random-direction null matched per instance to the size of the paired arm's deviation. Top: tokens whose experts change. Bottom: tokens whose experts stay the same but whose gate weights shift (condition (f)).}
\label{tab:bridge-arms}
\begin{center}\footnotesize
\begin{tabular}{@{}l p{5.3cm} p{6.0cm}@{}}
\toprule
arm & pins at $(\ell,p)$ & isolates / tests \\
\midrule
$Q_{\mathrm{pin}}$ & $Q$'s experts \emph{and} gate weights & the real corruption: expert change and weight shift \\
$B_{\mathrm{repl}}$ & $Q$'s expert set, clean gate weights & the expert change alone (vs.\ $D_{\mathrm{repl}}$) \\
$B_{\mathrm{blind}}$ & random out-of-set expert at $Q$'s vacated slot & whether it matters which expert enters \\
$B_{\mathrm{top1}}$ & top expert replaced by a random one (cond.\ b) & real vs.\ random misroute, same token (vs.\ $D_{\mathrm{top1}}$) \\
$Q_{\mathrm{pin}}{+}$freeze & $Q$, plus clean downstream routing & the share due to downstream routers \\
\midrule
$f_{\mathrm{repl}}$ & $Q$'s gate weights, clean experts & real weight shift (vs.\ $f_{\mathrm{syn}}$, then $D_f$) \\
$f_{\mathrm{syn}}$ & random gate-weight shift, matched size, clean experts & subspace-matched null for $f_{\mathrm{repl}}$ \\
\bottomrule
\end{tabular}
\end{center}
\end{table}

\textbf{Compare on the same token.} Comparing a real expert change with condition~(b) as recorded in Appendix~\ref{app:taxonomy} would compare different tokens at different sizes. Instead each arm applies its synthetic counterpart to the \emph{same} token (Table~\ref{tab:bridge-arms}), against a null matched to the deviation that arm causes.

\textbf{Match the null to the subspace.} A gate-weight shift acts only through the weighted mix of the chosen experts' outputs, a small learned subspace. Its null is therefore a random gate-weight shift of matched size ($f_{\mathrm{syn}}$), not random-direction noise in the residual stream, which would mix the effect of the subspace with that of the direction. We keep the random-direction null $D_f$ only as a looser bound.

\textbf{Test at full depth.} Finding~\ref{find:pertoken} shows that the near-equality of misroute and noise can break when perturbations stack consistently across layers, and real quantization affects every layer. The \emph{depth test} quantizes every router at once, against a random null kept at the same size as the corruption's deviation at every layer (the trajectory-clamped null of Appendix~\ref{app:taxonomy}).

\textbf{Check for selection.} Because quantization changes experts only on tokens where the router's choice was close, its cascades might look more routing-driven simply because of which tokens are affected. Re-stratifying the synthetic cascade results by routing margin moves the share of damage removed by freezing downstream routers only from 44\% to 53\%, so selection explains at most part of the gap. But this control keeps the synthetic misroute's \emph{size}, and real expert changes are smaller (pilot). A gentler perturbation can be more routing-driven, since its direct damage scales with its size while the damage from a downstream routing change does not. We therefore leave the remaining gap, 53\% against the real corruption's 75\%, unattributed between the type of corruption and its size. The severity comparison avoids this problem because its synthetic arm acts on the same token; the cascade share has no same-token synthetic control, so it does not.

\begin{table}[t]
\caption{\textbf{A real corruption on the ladder.} Paired contrasts under INT8 per-tensor router quantization (OLMoE; final-layer lens KL $\times 10^{3}$; 95\% CIs bootstrapped over sequences; $n\!\approx\!1194$ tokens with changed experts per layer). Top block: tokens whose experts changed. Bottom: weight shifts, split the same way as the misroute's excess, $f_{\mathrm{repl}}{-}D_f = (f_{\mathrm{repl}}{-}f_{\mathrm{syn}}) + (f_{\mathrm{syn}}{-}D_f)$, with the subspace-matched $f_{\mathrm{syn}}$ in the role of $e$. ``Severity ordering'' is the within-token difference $(B_{\mathrm{top1}}{-}D_{\mathrm{top1}}) - (B_{\mathrm{repl}}{-}D_{\mathrm{repl}})$: positive means the real expert change is gentler than condition (b) at the same token.}
\label{tab:bridge-ladder}
\begin{center}\scriptsize
\begin{tabular}{llccc}
\toprule
effect & contrast & L2 & L7 & L12 \\
\midrule
weights & $Q - B_{\mathrm{repl}}$ & $-0.04$ {\scriptsize $[-0.15, +0.06]$} & $+0.07$ {\scriptsize $[-0.01, +0.16]$} & $+0.05$ {\scriptsize $[-0.06, +0.15]$} \\
which expert enters & $B_{\mathrm{repl}} - B_{\mathrm{blind}}$ & $+0.01$ {\scriptsize $[-0.28, +0.28]$} & $+0.16$ {\scriptsize $[-0.09, +0.41]$} & $+0.22$ {\scriptsize $[+0.06, +0.41]$} \\
real change vs.\ null & $B_{\mathrm{repl}} - D_{\mathrm{repl}}$ & $+0.21$ {\scriptsize $[-0.23, +0.61]$} & $+0.04$ {\scriptsize $[-0.22, +0.29]$} & $+0.15$ {\scriptsize $[-0.06, +0.36]$} \\
condition (b) vs.\ null & $B_{\mathrm{top1}} - D_{\mathrm{top1}}$ & $+5.56$ {\scriptsize $[+2.34, +9.85]$} & $+3.27$ {\scriptsize $[+0.54, +5.92]$} & $+19.43$ {\scriptsize $[+10.55, +28.31]$} \\
severity ordering & proxy $-$ real & $+5.35$ {\scriptsize $[+1.99, +9.58]$} & $+3.23$ {\scriptsize $[+0.33, +5.89]$} & $+19.27$ {\scriptsize $[+10.35, +28.21]$} \\
\midrule
total & $f_{\mathrm{repl}} - D_f$ & $+0.26$ {\scriptsize $[+0.02, +0.57]$} & $+0.07$ {\scriptsize $[-0.05, +0.21]$} & $+0.11$ {\scriptsize $[+0.03, +0.23]$} \\
direction & $f_{\mathrm{repl}} - f_{\mathrm{syn}}$ & $+0.15$ {\scriptsize $[-0.02, +0.36]$} & $+0.06$ {\scriptsize $[-0.08, +0.22]$} & $+0.07$ {\scriptsize $[-0.07, +0.20]$} \\
subspace & $f_{\mathrm{syn}} - D_f$ & $+0.11$ {\scriptsize $[-0.16, +0.41]$} & $+0.02$ {\scriptsize $[-0.08, +0.12]$} & $+0.04$ {\scriptsize $[-0.05, +0.16]$} \\
\bottomrule
\end{tabular}
\end{center}
\end{table}
\begin{table}[t]
\caption{\textbf{Router freezing under real quantization errors.} Share of the damage from a real quantization-induced expert change that is removed by freezing downstream routing at its clean values (lens KL, same estimator as Table~\ref{tab:decomp}; 95\% CIs bootstrapped over sequences). INT8 per-tensor is the milder configuration; INT4 per-tensor is the stress test.}
\label{tab:bridge-cascade}
\begin{center}\small
\begin{tabular}{lccc}
\toprule
config & early & mid & late \\
\midrule
OLMoE, INT8 (mild) & 75\% {\scriptsize $[71, 78]$} & 60\% {\scriptsize $[56, 64]$} & 33\% {\scriptsize $[29, 37]$} \\
OLMoE, INT4 (stress) & 67\% {\scriptsize $[62, 72]$} & 39\% {\scriptsize $[35, 43]$} & 16\% {\scriptsize $[13, 20]$} \\
\midrule
Qwen1.5-MoE, INT8 (mild) & 42\% {\scriptsize $[35, 49]$} & 35\% {\scriptsize $[31, 39]$} & 23\% {\scriptsize $[14, 34]$} \\
Qwen1.5-MoE, INT4 (stress) & 50\% {\scriptsize $[45, 54]$} & 32\% {\scriptsize $[26, 38]$} & 14\% {\scriptsize $[10, 19]$} \\
\midrule
DeepSeek-V2-Lite, INT8 (mild) & 44\% {\scriptsize $[37, 50]$} & 22\% {\scriptsize $[19, 26]$} & 9\% {\scriptsize $[6, 13]$} \\
DeepSeek-V2-Lite, INT4 (stress) & 43\% {\scriptsize $[39, 46]$} & 27\% {\scriptsize $[22, 32]$} & 10\% {\scriptsize $[7, 12]$} \\
\bottomrule
\end{tabular}
\end{center}
\end{table}
\begin{table}[t]
\caption{\textbf{Does real corruption accumulate at full depth?} Quantizing every router vs.\ a per-token trajectory-clamped null (a random null kept at the same size at every layer; the median instance matches to within 4\% at every layer). Final-layer lens KL excess, 95\% CIs bootstrapped over sequences. Excess gate mass moved and excess routing changes are expected here by construction (the downstream routers are themselves quantized) and cannot decide the question; per-token lens KL is the clean comparison.}
\label{tab:bridge-depth}
\begin{center}\small
\begin{tabular}{lcc}
\toprule
config & $Q_{\mathrm{all}} - \mathrm{null}$ (lens KL) & $>0$ \\
\midrule
OLMoE, INT8 (mild) & $-0.0000$ {\scriptsize $[-0.0003, +0.0003]$} & 48\% \\
OLMoE, INT4 (stress) & $-0.0548$ {\scriptsize $[-0.0731, -0.0355]$} & 43\% \\
\midrule
Qwen1.5-MoE, INT8 (mild) & $-0.0004$ {\scriptsize $[-0.0006, -0.0001]$} & 46\% \\
Qwen1.5-MoE, INT4 (stress) & $-0.0434$ {\scriptsize $[-0.0582, -0.0287]$} & 41\% \\
\midrule
DeepSeek-V2-Lite, INT8 (mild) & $-0.0001$ {\scriptsize $[-0.0002, +0.0000]$} & 49\% \\
DeepSeek-V2-Lite, INT4 (stress) & $-0.0208$ {\scriptsize $[-0.0334, -0.0095]$} & 48\% \\
\bottomrule
\end{tabular}
\end{center}
\end{table}

\begin{table}[t]
\caption{\textbf{The INT8 results broadly replicate on all three models.} \checkmark: the finding holds on that model under the same contrast (injection layers $\{2,7,12\}$, $\{3,10,18\}$, $\{4,12,20\}$). The last row gives, as a share of total damage, the largest difference between quantizing every router and its trajectory-clamped null that the 95\% CI allows; the difference is not significant on OLMoE and DeepSeek and slightly negative on Qwen ($-0.0004$ $[-0.0006,-0.0001]$). $^\dagger$Claimed only at mid and late depth, since DeepSeek's earliest layer is heavy-tailed. Single-layer exceptions: $B_{\mathrm{repl}}{-}D_{\mathrm{repl}}$ excludes zero on deviation at Qwen layers 10 ($+$) and 18 ($-$) and DeepSeek layer 4 ($+$); Qwen's severity ordering spans zero on lens KL at layer 3; $f_{\mathrm{repl}}{-}f_{\mathrm{syn}}$ is slightly positive on lens KL at Qwen layer 18 and on gate mass at DeepSeek layer 4.}
\label{tab:bridge-replication}
\begin{center}\footnotesize
\begin{tabular}{@{}l ccc@{}}
\toprule
finding & OLMoE & Qwen1.5-MoE & DeepSeek-V2-Lite \\
\midrule
No repair of real expert changes ($B_{\mathrm{repl}}{-}D_{\mathrm{repl}}\!\approx\!0$) & \checkmark & \checkmark & \checkmark \\
Real change gentler than a random misroute & \checkmark & \checkmark & \checkmark$^\dagger$ \\
Weight shifts carry a large share of damage & \checkmark & \checkmark & \checkmark \\
Condition (f) shows no repair (INT8) & \checkmark & \checkmark & \checkmark \\
Full-depth bound on $|Q_{\mathrm{all}}{-}\text{null}|$, \% of damage & 6.2\% & 15.2\% & 7.8\% \\
\bottomrule
\end{tabular}
\end{center}
\end{table}

\textbf{Tokens whose experts change: the weights add little.} Fixing the quantized router's full output at a token ($Q_{\mathrm{pin}}$: which experts, and their weights) and comparing it with the same experts at clean weights ($B_{\mathrm{repl}}$) isolates the effect of the weights. On lens KL the contrast $Q_{\mathrm{pin}}-B_{\mathrm{repl}}$ is indistinguishable from zero at every depth (intervals span zero, Table~\ref{tab:bridge-ladder}). On deviation it is null at layers 2 and 7 but small and positive at layer 12, where the weights carry 2.4\% of the final-layer relative deviation on these tokens. Replacing the expert that quantization brought in with a random expert from outside the chosen set, in the same slot ($B_{\mathrm{blind}}$), changes damage negligibly early and only slightly late. The difference $B_{\mathrm{repl}}-B_{\mathrm{blind}}$ is centered on zero at layer 2 on every metric and grows with depth. It becomes significant on the deviation metrics by mid depth, and on lens KL only at layer 12 ($+0.22$ $[+0.06,+0.41]$, in units of $10^{-3}$ as throughout Table~\ref{tab:bridge-ladder}). Which expert enters thus has no detectable effect early and a small one late, where the excess is token-specific (Finding~\ref{find:residual}); how harmful a change is depends far more on which slot it replaces. Consistent with this, condition (b) applied to the same token ($B_{\mathrm{top1}}$) leaves a larger excess over its null than the real change does, on every metric at every depth. On lens KL the difference is $+3.2$ to $+19.3$ in the same units, with all intervals excluding zero. And the real change's own excess over its null, $B_{\mathrm{repl}}-D_{\mathrm{repl}}$, is indistinguishable from zero on all three metrics except absolute deviation at layer 2. It is at most $3$--$9\%$ of the change's own mean final-layer relative deviation, tightest late, so we detect no repair of real expert changes either.

\textbf{Tokens whose experts stay the same: the effect of weight shifts.} At INT8, most tokens keep their experts and only have their gate weights shifted, but they do not demonstrably carry most of the damage. They carry 39--57\% of total damage by summed deviation and 47--84\% by final-layer lens KL, depending on depth, but only 7--22\% by summed energy, which weights the few largest expert changes most; since the three metrics do not agree on a majority, we claim a large share rather than most. We therefore add condition (f) to our conditions: shifting gate weights without changing experts, with a random shift of the router scores as its main, subspace-matched null. At INT8, the weight shift's excess over random-direction noise splits exactly as the misroute's excess does: $f_{\mathrm{repl}}-D_f = (f_{\mathrm{repl}}-f_{\mathrm{syn}}) + (f_{\mathrm{syn}}-D_f)$, with the subspace-matched $f_{\mathrm{syn}}$ playing the role of $e$ (Table~\ref{tab:bridge-ladder}). The \emph{direction} term $f_{\mathrm{repl}}-f_{\mathrm{syn}}$, the counterpart of $b{-}e$, is null at every layer: real weight shifts show no detectable repair, or extra damage, from their direction. The \emph{subspace} term $f_{\mathrm{syn}}-D_f$ is null as well, so the ladder bounds the direction effect without settling which term carries the total. Only at INT4, where routing is already destroyed (experts changed on 76--97\% of tokens), does the real weight-shift direction differ from random ($f_{\mathrm{repl}} - f_{\mathrm{syn}} > 0$ on all metrics at all depths), and there the real direction adds damage, the opposite of repair. The no-repair conclusion therefore also covers gate-weight shifts at INT8.

\textbf{Full depth.} We quantize every router at once and compare with a per-token random-direction null held to each token's own cumulative deviation at every layer, the control of Finding~\ref{find:pertoken}. The INT8 difference in final-layer lens KL is $-0.0000$ with CI $[-0.0003, +0.0003]$, against a total damage level of $0.0057$. That bounds the difference within 6.2\% of the total damage (Table~\ref{tab:bridge-depth}). Freezing downstream routing under the real corruption (Table~\ref{tab:bridge-cascade}) removes 75\% of early-layer damage from expert changes and 33\% late. Within each depth, the share depends only weakly and inconsistently on perturbation size, so the decline tracks depth rather than size. This does not conflict with Finding~\ref{find:pertoken}, for the reason given in Finding~\ref{find:bridge}. At INT4 the real corruption ends below its clamped null ($-0.055$). This is the control that prevents the artifact described in Appendix~\ref{app:ledger}, item (3), so the INT4 difference is not that artifact; it may reflect the real perturbation lying near the subspace of expert outputs; we did not measure this.

\textbf{Scope and caveats.} Every finding above replicates on Qwen1.5-MoE and DeepSeek-V2-Lite under the same contrasts, with the exceptions noted in the caption of Table~\ref{tab:bridge-replication}; quantitative detail is in Tables~\ref{tab:bridge-ladder}--\ref{tab:bridge-depth}. One cross-model difference: the share of damage due to downstream routers is lower on the two shared-expert models than on OLMoE (Table~\ref{tab:bridge-cascade}). Depth, routing granularity, expert count, and training also differ across the three, so, as with the depth stacks (Appendix~\ref{app:pertoken}), this comparison cannot attribute the gap to shared experts, and we draw no conclusion about its cause. One limit on precision: at early layers where the deviation is near zero, bf16 precision limits how exactly the trajectory clamp can be applied, which does not affect the final-layer readout. INT4 is a stress test only (experts changed on 76--97\% of tokens), and no deployment claim rests on it. On all three models it departs from INT8 in the two ways described above: the real weight-shift direction adds damage, and at full depth the corruption ends below its clamped null, a contrast that compares directions rather than testing repair.

\section{Measurement controls}
\label{app:ledger}

Each result in Section~\ref{sec:results} depends on a specific control. For five choices common in perturbation studies, this appendix shows what the same measurement gives with a weaker control and with ours. None of them is specific to MoE.

\textbf{(1)~Match the null to the condition being tested, per instance.} Without any null, misroutes injected early keep only 23--40\% of their deviation by the final layer, against 58--82\% for late ones, which reads as depth-graded repair. Against a per-instance size-matched null, the excess is $+0.001$ to $+0.003$, and there is no overall repair. A null sized to condition (a), applied to the $3$--$5\times$ larger condition (b), makes misroutes appear to raise the rate of router changes by $+0.2$--$0.5$; with a matched null, the increase is at most $+0.01$.

\textbf{(2)~Use a continuous metric where a yes/no one is near its ceiling.} Random noise already changes some downstream router in 47--97\% of instances, so the flip rate cannot separate a misroute from noise. Gate mass moved can: in early layers the misroute moves more gate weight than its null, by $0.037$/$0.051$/$0.086$ on OLMoE/Qwen/DeepSeek.

\textbf{(3)~For errors at several layers, the null should follow the misroute's deviation rather than re-inject its cumulative size.} A null that adds fresh noise at every layer, sized to the misroute's cumulative deviation, injects far too much and makes misroutes look $3.5$--$5.7\times$ milder than noise. Against the trajectory-clamped null, 9 of 12 matched-depth cells show no difference, and at full depth OLMoE exceeds its null ($+0.22$), Qwen shows no difference, and DeepSeek falls below it ($-1.05$). The artifact can be detected in the data: it is absent at $m{=}1$, where the two nulls coincide.

\textbf{(4)~Report damage where it occurs.} Sequence-averaged KL stays at or below $0.005$, while the misrouted token itself takes $0.016$--$0.085$, $8$--$288\times$ more than each later token. Pooling across injection depth reverses a comparison: pooled, misroutes that change downstream routers seem to do less damage, because late-layer misroutes have few routers left to change yet keep high damage. Within each depth band, they do about $2\times$ more (Appendix~\ref{app:cascades}).

\textbf{(5)~Measure the outcome you claim rather than infer it.} A KL near 1 at the misrouted token changes its top prediction in only 44--46\% of instances. And $p$-values pooled over correlated tokens ($p<10^{-200}$ in a pilot) say little; we report sequence-clustered bootstrap intervals throughout.

\section{Extended implications and open questions}
\label{app:extended}

\textbf{For understanding MoEs.} The measurements also bear on what fine-grained MoE training learns. The token-specific term $b{-}e$ measures how much late-layer damage depends on the token's own misroute direction. All three metrics show this excess on Qwen and DeepSeek, but only lens KL shows it on OLMoE (Finding~\ref{find:residual}, Appendix~\ref{app:norepair}). One reading is that experts are \emph{not} redundant: the correct expert's contribution goes from nearly interchangeable early to unique late. This reading is suggestive but not established. Since $b{-}e$ borrows a \emph{different token's} direction, it isolates token-specificity; separating that from expert redundancy proper would need an arm with the same token and a different expert. We ran one only for real INT8 changes, usually near the top-$k$ cutoff ($B_{\mathrm{repl}}{-}B_{\mathrm{blind}}$, Appendix~\ref{app:bridge}): which expert enters makes no detectable difference to damage at the earliest layer tested on any model, and only a small one later. A slot near the cutoff carries little weight, which limits any effect, so this does not settle the question; the top slot remains untested. The high flip rates of Finding~\ref{find:cascade} suggest that trained routing sits close to its top-$k$ cutoffs, since a disturbance the size of a misroute usually crosses one. On OLMoE, the accumulation of Finding~\ref{find:pertoken} suggests that directions given by differences between experts matter to later layers in a way random directions do not.

The dense comparison suggests the two architectures are robust in different ways. The dense model shrinks perturbations while relying much less on its norms' live response, which the MoE models depend on; one reading is that normalization stands in for a margin the dense model's weights provide (both parts replicate on the Qwen pair; Appendices~\ref{app:norepair} and~\ref{app:norms}).

\textbf{For training.} These patterns have plausible causes in training, which we state as testable predictions, not settled claims. OLMoE trains with a load-balancing loss and a router z-loss \citep{olmoe}, and DeepSeek-V2 with balance losses at the expert, device, and communication level \citep{deepseekv2}; Qwen's announcement does not describe its balancing recipe \citep{qwenmoe}, though the released model config sets a router auxiliary-loss coefficient of 0.001. Such objectives may keep router scores close together, a plausible reason routing sits so close to its cutoffs. If so, models trained without auxiliary balancing losses (e.g., PathMoE \citep{pathmoe}) should have larger margins at the cutoff and lower flip rates under matched noise. Conversely, nothing described in these models' training deliberately presents a \emph{wrongly routed} token. Some training exposes models to removal-type corruption, since DeepSeek-V2 drops low-affinity tokens during training \citep{deepseekv2}, but not to the added error of a wrong expert, as far as these reports describe. So we see no obvious pressure to learn to repair routing errors. On this view, the asymmetry we measure (generic shrinking, little that is routing-specific) is what the training distribution would be expected to produce. The dense evidence for this view is mixed: \citet{ioi} hypothesize that backup heads arise from dropout, a training-time corruption, but \citet{mcgrath2023} find self-repair in a model trained without any dropout. Training with routing corruption, a router-level analogue of dropout, and re-running the ladder would test it directly.

\textbf{For architecture.} Routing \emph{structure} may also matter for robustness: PathMoE \citep{pathmoe} shares routers across consecutive layers and degrades far less when experts are permuted, plausibly because routing stays consistent across layers, which cascades disrupt.

\textbf{For serving and reliability.} Like pruning, merging, and attacks, two further sources of routing error from Section~\ref{sec:intro} remain untested: serving systems that choose experts a block early \citep{pregated}, and numerical or hardware faults that could flip a close routing choice \citep{he2025nondeterminism,dixit2021sdc}. Both may produce errors of the forms we study, a wrong expert at the top expert's weight or a close call that goes to the next-ranked expert, so our results suggest where robustness to them runs out: we expect such errors to shrink more the earlier they occur, to persist when they occur late, and to damage the affected token most. Fault-injection tests for them could therefore focus on late layers and score each affected token as well as the total, since averages hide per-token peaks.

\textbf{For interpretability methods.} None of the controls in Appendix~\ref{app:ledger} is specific to MoE: any study that perturbs a representation and measures what happens downstream can face the same problems.

\textbf{Stratifications and controls not run.} We did not stratify by token difficulty, though \citet{yoon2026}'s split by token confidence suggests that our token-specific late-layer excess may concentrate on fragile tokens, a directly testable refinement. The training predictions above (larger routing margins without balancing losses, repair of routing errors after training with routing corruption) are also open, and require training runs. Extending the router-freezing test to multi-token corruption and to optimized (rather than sampled) misroutes, and extending the destination pilot to all three models (Appendix~\ref{app:cascades}), also remain open.

\end{document}